\documentclass[a4paper,fleqn]{cas-dc}
\usepackage[numbers]{natbib}
\usepackage{booktabs}
\usepackage{tabularx}
\usepackage{multirow}
\usepackage{array}
\usepackage{url}
\usepackage{ulem} 
\usepackage{makecell}
\usepackage{bm}
\usepackage{amsmath}

\def\tsc#1{\csdef{#1}{\textsc{\lowercase{#1}}\xspace}}
\tsc{WGM}
\tsc{QE}
\tsc{EP}
\tsc{PMS}
\tsc{BEC}
\tsc{DE}
\begin{document}
\let\WriteBookmarks\relax
\def\floatpagepagefraction{1}
\def\textpagefraction{.001}
\shorttitle{Attention-Guided Multimodal Physiological Signal Fusion Network for Driver Cognitive Workload Recognition}
\shortauthors{W.Z. Liu et~al.}

\title [mode = title]{Attention-Guided Multimodal Physiological Signal Fusion Network for Driver Cognitive Workload Recognition}                      

\author[1]{Wenzhuo Liu}
\ead{wzliu@bit.edu.cn}

\author[1]{Yifan Duan}
\ead{yfduan@bit.edu.cn}

\author[2]{Qiannan Guo}
\ead{guoqiannan1203@163.com}

\author[1]{Yunsheng Du}
\ead{yunsheng_du@bitzh.edu.cn}

\author[1]{Zhaokun Chen}
\ead{zk.chen@bit.edu.cn}

\author[1]{Zikun Zhou}
\ead{zikun.zhou@bit.edu.cn}

\author[3]{Zirui Li}
\ead{ziruili.work.bit@gmail.com}

\author[3]{Chen Lv}
\ead{lyuchen@ntu.edu.sg}

\author[1]{Wenshuo Wang}
\ead{ws.wang@bit.edu.cn}
\cormark[1]

\author[2]{Huaping Liu}
\ead{hpliu@tsinghua.edu.cn}

\affiliation[1]{organization={Energy and Transportation Domain, Beijing Institute of Technology}, 
                city={Zhuhai},
                postcode={519088}, 
                country={China}}

\affiliation[2]{organization={Department of Computer Science and Technology, Tsinghua University},
                 city={Beijing},
                postcode={100084}, 
                country={China}}

\affiliation[3]{organization={School of Mechanical and Aerospace Engineering, Nanyang Technological University},
                city={Singapore},
                postcode={639798}, 
                country={Singapore}}

\cortext[cor1]{Corresponding author}

\nonumnote{This work was supported by the National Natural Science Foundation of China (Grant No. 52572469) and the Beijing Natural Science Foundation (Grant No. L2609090).}

\begin{abstract}
Driver cognitive workload recognition is crucial for driving safety and intelligent driving assistance systems. Multimodal physiological signals provide a promising approach for cognitive workload assessment by directly reflecting human drivers' internal cognitive states. However, multi-scale spatio-temporal variations in physiological signals and temporal asynchrony across modalities limit the modeling of cognitive workload-related information (e.g., short-term fluctuations, long-term temporal dependencies). To address these issues, we propose an Attention-Guided Multimodal Physiological Signal Fusion Network (AMPF-Net), which utilizes EEG, ECG, EDA, and gaze for end-to-end driver cognitive workload recognition. The proposed network consists of two key components: Global-Local Spatio-Temporal Feature Extraction Backbone (GL-STFB) and Round-Robin Cross-Attention Fusion Module (RCFM). GL-STFB extracts workload-related features through multi-scale spatio-temporal modeling and cross-scale interaction. RCFM employs a round-robin cross-attention mechanism to select and align complementary cross-modal features at different time steps, improving the quality of fused features. We evaluate the proposed method on the public CL-Drive, CLARE, and ADABase datasets using both 10-fold and leave-one-subject-out cross-validation. Experimental results show that AMPF-Net achieves state-of-the-art performance under multiple modality combinations. The code is available at \url{https://github.com/Wenzhuo-Liu/AMPF-Net}.
\end{abstract}


\maketitle

\section{Introduction}
Approximately 1.35 million people die in traffic accidents worldwide each year, a substantial proportion of which are associated with excessive cognitive workload induced by drivers performing multiple tasks simultaneously \cite{angkan2024multimodal,liu2025mmtl,liu2025umd}. In recent years, Advanced Driver Assistance Systems (ADAS) have enabled intelligent vehicles with functionalities such as automatic emergency braking and lane-keeping assistance, aiming to reduce drivers’ task load \cite{huang2024effect,liu2025tem,liu2024glmdrivenet,yang2026crossray3d,tan2025samoccnet}. However, existing studies indicate that the introduction of ADAS does not significantly alleviate drivers’ cognitive load \cite{stapel2019automated}. Instead, the need to continuously monitor additional assistance systems may further increase cognitive burden \cite{wang2026driver}. Excessive cognitive workload can impair drivers’ risk perception and decision-making abilities. Therefore, accurate recognition of driver cognitive workload is important for driving safety and can provide a basis for risk warning and human-machine collaboration \cite{yang2023real}.

Existing studies on driver cognitive workload recognition primarily rely on three types of signals: physiological signals (e.g., electroencephalography (EEG) and electrocardiography (ECG)), behavioral signals (e.g., facial expressions and body posture), and vehicle dynamics signals (e.g., speed and steering) \cite{debie2019multimodal,yang2023real}. Among these, physiological signals more directly reflect drivers’ internal cognitive states and exhibit strong objectivity and cross-subject robustness, making them a primary data source for cognitive workload recognition \cite{wang2026driver,chen2025effects,shen2025ua,zhang2027novel}. Some studies recognize cognitive workload based on a single physiological modality \cite{zhou2025cross}. For example, Arutyunova et al. assessed driver cognitive workload by analyzing heart rate dynamics \cite{arutyunova2024heart}, while Barua et al. modeled cognitive workload using EEG signals and achieved classification across multiple scenarios \cite{barua2017classifying}. However, driver cognitive workload is not determined by a single physiological process but arises from the combined effects of central neural activity, autonomic responses, and physiological regulation mechanisms. Therefore, a single or limited number of modalities is insufficient to fully capture the driver’s complex and evolving cognitive state \cite{debie2019multimodal}.

Multimodal physiological signals can comprehensively reflect the driver’s cognitive workload state. However, modeling intra-modality temporal variations and inter-modality complementary relationships remains a core challenge \cite{kosch2023survey}. Existing approaches have gradually evolved from traditional paradigms based on hand-crafted features and classical machine learning to end-to-end deep learning models based on CNNs, LSTMs, and Transformers \cite{palinko2010estimating,
pillai2022eye,wang2026driver}. By leveraging neural networks to capture temporal dependencies and learn cross-modal representations, these methods have improved temporal feature extraction and multimodal fusion.

Despite these advances, one key issue that still limits model performance is the insufficient modeling of interactions among features at different temporal scales. Physiological signals related to cognitive workload typically contain both short-term local fluctuations and long-term evolving trends \cite{liu2024msvtnet,wang2026driver}. For example, short-term changes in pupil diameter can reflect the cognitive demands of responding to unexpected road conditions, while mean pupil diameter over a longer interval can reflect the overall task demands of routine driving \cite{radhakrishnan2023using}. Together, these complementary cues can provide a more complete basis for recognizing driver cognitive workload. Existing methods often extract multi-scale features using parallel branches with different temporal receptive fields and combine them by direct concatenation or fixed weighting \cite{han2025spatial,santamaria2020eeg}. These operations aggregate information from different scales but have limited capacity to model the importance of each scale, which may bias the model toward a specific scale and limit the collaborative representation capability of multi-scale features for driver cognitive workload \cite{bhatti2025clare}. Over-reliance on short-term features makes the model susceptible to noise and transient fluctuations, while reliance on long-term features may overlook rapid changes in cognitive workload.

In recent years, some studies have introduced gating or attention mechanisms to alleviate this issue by computing sample-level weights that dynamically adjust the contributions of the scale branches based on the current input \cite{tao2023adfcnn,xu2025emotion}. These methods have been effective with single-modality physiological input. With multimodal physiological input, the importance of features at different scales varies across modalities because of their distinct temporal dynamics \cite{azad2025single}. For example, shorter temporal scales help capture rapid fluctuations in EEG signals, whereas longer temporal scales are better suited to characterizing gradual changes in electrodermal activity (EDA) \cite{lohani2019review}. Relying solely on sample-level weights makes it difficult to capture differences in scale preferences across modalities, limiting how effectively multi-scale features can be used for each modality. Therefore, a key challenge in feature extraction from multimodal physiological signals is how to account for sample-level weights while preserving each modality’s scale preferences.

With multimodal input, effective fusion of complementary features across modalities is essential. However, different physiological signals respond to cognitive workload changes at varying rates and for different durations, causing workload-related features to emerge at different time points across modalities \cite{yang2024asynchronous}. For example, gaze signals can quickly reflect attention changes, whereas ECG and EDA often exhibit delayed responses \cite{li2024incongruity}. This temporal asynchrony across modalities poses a challenge for the fusion of multimodal physiological features. One class of methods uses direct concatenation or fixed-weight fusion \cite{azad2025single, liu2024glmdrivenet, angkan2024multimodal}. These methods lack explicit modeling of temporal correspondences between features from different modalities, which can lead to feature misalignment and make it difficult to capture complementary information that emerges at different time points \cite{shen2026emotion}. Another class of methods pairs the input modalities and uses cross-attention to establish correspondences between features at different time points within each pair \cite{wang2026driver}. Although these methods account for the temporal dimension of modality features, each fusion operation involves only two modalities, limiting their ability to fully model the complementary relationships among all input modalities and potentially causing them to miss cognitive workload cues that can only be identified by jointly considering multiple modalities \cite{li2024incongruity}. Moreover, as the number of input modalities increases, the number of pairwise fusion operations grows quadratically, limiting the scalability of these methods.

To address these challenges, we propose an Attention-Guided Multimodal Physiological Signal Fusion Network (AMPF-Net), which simultaneously utilizes EEG, ECG, EDA, and gaze to perform end-to-end driver cognitive workload recognition. First, we design a novel Global-Local Spatio-Temporal Feature Extraction Backbone (GL-STFB) to comprehensively extract key features of each modality from different temporal scales and spatial dimensions. Within this backbone, we introduce a Cross-Scale Interaction Module (CSIM), which jointly models sample-level and modality-level weights to capture the dynamic variations of the current input sample and the inherent preferences of different physiological modalities across scale receptive fields, thereby improving the model's ability to extract features from each modality. Furthermore, we design a Round-Robin Cross-Attention Fusion Module (RCFM), where each modality is sequentially treated as the query to perform cyclic cross-attention operations. This allows the model to select and align discriminative information across all time steps of the other modalities during fusion, effectively alleviating temporal asynchrony of task-relevant information among different physiological signals. We conduct experiments on the public datasets CL-Drive, CLARE, and ADABase under both 10-fold and leave-one-subject-out cross-validation, and the results show that AMPF-Net achieves leading recognition performance across a range of input modality configurations.

In summary, our contributions are fourfold:

\begin{itemize}
    \item [$\bullet$] We propose AMPF-Net, an end-to-end network framework for driver cognitive workload recognition based on multimodal physiological signal fusion, which provides an effective solution for the joint modeling and fusion of heterogeneous temporal signals.
    \item [$\bullet$] We introduce GL-STFB, which jointly extracts key features from different physiological signals through multi-scale spatio-temporal modeling and cross-scale interaction with sample- and modality-level weighting.
    \item [$\bullet$] We design RCFM, which employs round-robin cross-attention to select and align cross-modal key features across all time steps, thereby improving the effectiveness of multimodal fusion.
    \item [$\bullet$] Our model achieves state-of-the-art performance across the evaluated modality combinations on the public CL-Drive, CLARE, and ADABase datasets under 10-fold and leave-one-subject-out cross-validation.
\end{itemize}

\section{Related work}
\label{sec:Related work}

\subsection{Driver cognitive workload recognition}
\label{Driver Cognitive Workload Recognition}

Driver cognitive workload recognition has evolved from hand-crafted feature analysis with traditional machine learning methods to end-to-end deep learning modeling. Early studies primarily focused on designing hand-crafted features from specific physiological or behavioral signals to analyze their relationships with drivers’ cognitive states. For example, Palinko et al. measured pupil size using a remote eye tracker and found strong consistency with driving performance metrics, demonstrating the effectiveness of eye-tracking features for workload monitoring \cite{palinko2010estimating}. Building upon this, researchers further combined hand-crafted features with traditional machine learning classifiers to enable automatic workload recognition. For instance, Pillai et al. extracted features such as nearest neighbor index, eye movement entropy, and gaze transition entropy, and employed a Naive Bayes classifier to estimate driver cognitive workload \cite{pillai2022eye}. End-to-end deep learning methods reduce reliance on hand-crafted features and improve the modeling of complex temporal patterns. For example, Wang et al. proposed CogFormer, which employs a multi-stream Transformer to extract features directly from raw ECG, EDA, and RESP signals, enabling end-to-end recognition of driver cognitive workload \cite{wang2026driver}.

\subsection{Feature extraction from physiological signals}
\label{Feature Extraction from Physiological Signals}

Physiological signals often exhibit both rapid fluctuations and gradual changes, making it difficult to capture important features at different scales with a single temporal receptive field. To address this issue, existing studies use parallel convolutional branches with different temporal receptive fields to extract multi-scale features. For example, EEG-Inception uses convolutional kernels of different lengths to extract EEG features at multiple temporal scales and then concatenates the branch outputs for event-related potential classification \cite{santamaria2020eeg}. These methods typically integrate features from different scales through direct concatenation, with limited consideration of differences in feature importance across scales. Consequently, the model may rely excessively on information from a single scale and fail to fully exploit the complementarity of features across scales.

To address this limitation, more recent studies have introduced attention or gating mechanisms to compute sample-level weights, enabling adaptive integration of multi-scale information based on the current input. ADFCNN \cite{tao2023adfcnn} and MSVTNet \cite{liu2024msvtnet}  both concatenate features from different scales and then apply self-attention to weight and integrate the concatenated features. THHSCA \cite{xu2025emotion} uses a Cross-Scale Transformer (CST) that applies cross-attention to model relationships among features at different temporal scales for each input sample, thereby enhancing multi-scale feature representations. These methods primarily target a single physiological modality. With multimodal physiological inputs, the modalities exhibit different temporal dynamics, and the importance of features at each scale varies across modalities. Computing weights solely from the current sample makes it difficult to capture each modality's relatively stable scale preferences, limiting the model's ability to effectively use features at different scales in multimodal settings \cite{lohani2019review}.

\subsection{Multimodal fusion}
\label{Multimodal Fusion}

Driver cognitive workload is a multidimensional state shaped by multiple factors, making it difficult for a single modality to comprehensively and stably capture its dynamic variations \cite{yang2023real,wang2026driver,huang2024mfe,zhang2026r2g}. Although unimodal methods may achieve good performance in controlled settings, they are vulnerable to data noise and signal interruptions in real-world scenarios \cite{debie2019multimodal}. Therefore, multimodal fusion is crucial for improving the robustness of cognitive workload estimation.

In recent years, multimodal approaches to cognitive workload recognition have gained increasing attention. For example, Liu et al. simultaneously collected EEG and fNIRS signals and modeled them separately according to their different temporal response characteristics. By fusing the outputs of two modality-specific classifiers, they achieved recognition of three levels of mental workload induced by the n-back task \cite{liu2017mental}. Wei et al. concatenated hand-crafted features extracted from EEG, eye-tracking, and ECG into a unified feature vector and fed it into a single classifier for high- and low-level workload recognition, demonstrating the superiority of multimodal feature combinations over unimodal approaches \cite{wei2014theoretical}.

Although multimodal methods have shown advantages over unimodal approaches in cognitive workload estimation, existing fusion strategies are still mainly based on decision-level averaging or simple feature-level concatenation, which fail to fully model cross-modal complementarity \cite{kosch2023survey,gong2022multi,liu2026uv,tan2025graph,liu2024fmdnet,gong2023sifdrivenet}. Moreover, physiological signals exhibit inherent temporal asynchrony, where task-relevant information across modalities is temporally misaligned \cite{yang2024asynchronous,shen2026emotion}. Simple concatenation not only fails to achieve effective complementarity, but may also align irrelevant information, introducing noise and degrading fusion effectiveness \cite{li2024incongruity,zhang2026r2g}. Therefore, how to select and align task-relevant information across all time steps of different physiological modalities remains a key challenge in multimodal cognitive workload recognition.

\begin{figure}
	\centering
	\includegraphics[width=\columnwidth]{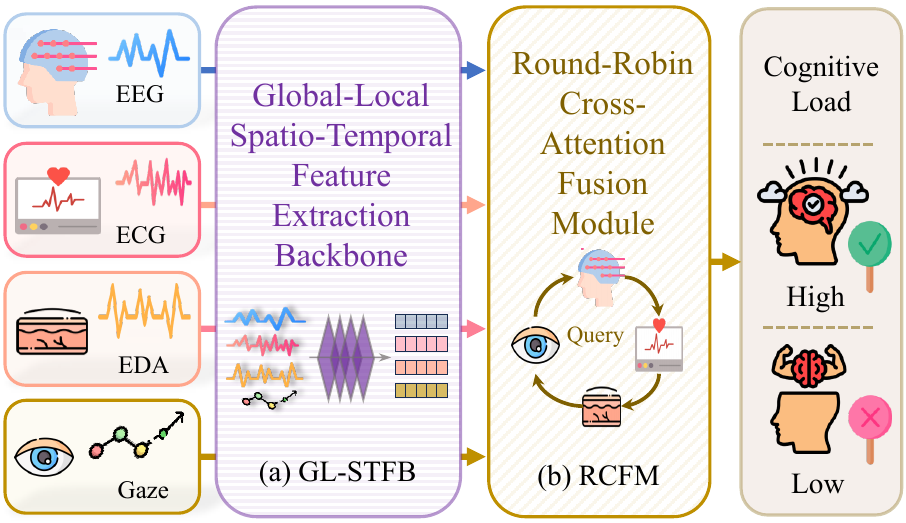}
	\caption{Overall pipeline of AMPF-Net. AMPF-Net consists of two primary components: a Global-Local Spatio-Temporal Feature Extraction Backbone (GL-STFB) and a Round-Robin Cross-Attention Fusion Module (RCFM).}
	\label{fig1}
\end{figure}

\section{Method}
\label{Method}

\subsection{Problem formulation}
\label{Problem Formulation}

Driver cognitive workload recognition is formulated as a supervised classification problem, where cognitive workload levels are used as labels. We define the dataset $\mathcal{X}$ as follows:
\begin{equation}
\mathcal{X}=\{(\mathbf{U}_i^{\mathrm{EEG}},
\mathbf{U}_i^{\mathrm{ECG}},
\mathbf{U}_i^{\mathrm{EDA}},
\mathbf{U}_i^{\mathrm{gaze}},l_i)\}_{i=1}^{M},
\end{equation}
where $\mathbf{U}_i^{\mathrm{EEG}}$, $\mathbf{U}_i^{\mathrm{ECG}}$, $\mathbf{U}_i^{\mathrm{EDA}}$, and $\mathbf{U}_i^{\mathrm{gaze}}$ denote the EEG, ECG, EDA, and gaze signal sequences in the $i$-th trial, respectively; $l_i \in \{0,1\}$ represents the corresponding driver cognitive workload label (0 for low workload and 1 for high workload); and $M$ is the total number of samples.

The driver cognitive workload recognition task aims to identify the corresponding cognitive workload level $\hat{l}_i$ based on physiological signal sequences:
\begin{equation}
\hat{l}_i
= \operatorname*{arg\,max}_{\ell \in L}
p(\ell \mid \mathbf{U}_i^{\mathrm{EEG}},\mathbf{U}_i^{\mathrm{ECG}},\mathbf{U}_i^{\mathrm{EDA}},\mathbf{U}_i^{\mathrm{gaze}}),
\end{equation}
where $L=\{0,1\}$ denotes the label set of cognitive workload levels.

We define the raw physiological signal sequence of a single modality (i.e., EEG, ECG, EDA, or gaze) in a single trial as $T \in \mathbb{R}^{1 \times C \times K}$, with the corresponding label $l \in \{0,1\}$, where $C$ and $K$ denote the number of channels and the number of time steps, respectively.

\subsection{Network overview}
\label{Network Overview}

AMPF-Net consists of two core components (Fig. \ref{fig1}): GL-STFB and RCFM. Given raw multimodal physiological signals as input, GL-STFB first performs multi-scale spatio-temporal feature extraction and integration for each modality independently. The extracted features from the four modalities are then fed into RCFM, where cross-modal feature fusion is achieved via a round-robin cross-attention mechanism. This design enables the model to select and align task-relevant information across modalities and all time steps, thereby alleviating temporal asynchrony in physiological signals and improving the quality of fused features. Finally, the fused features are passed to a classifier to predict the cognitive workload level (i.e., high or low).

\begin{figure*}
	\centering
	\includegraphics[width=\textwidth]{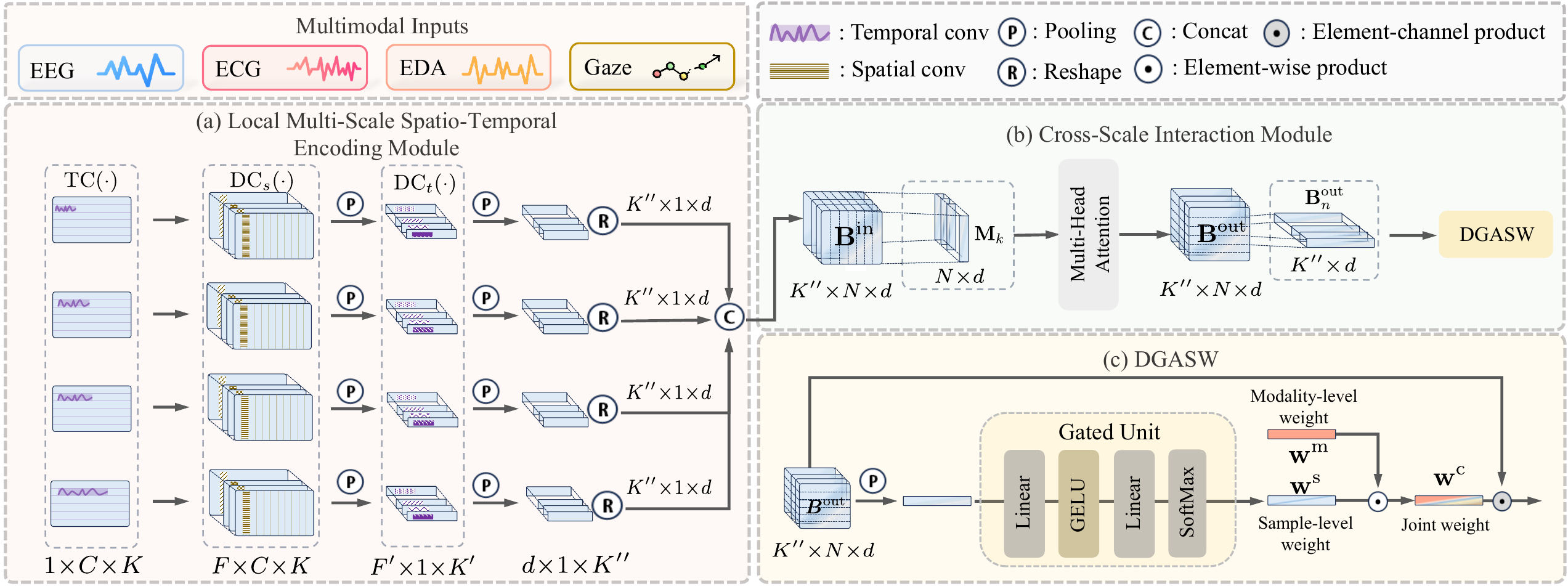}
	\caption{Algorithmic workflow of GL-STFB.}
	\label{fig2}
\end{figure*}

\subsection{GL-STFB}
\label{GL-STFB}

As shown in Fig.~\ref{fig2}, GL-STFB consists of two modules: a Local Multi-Scale Spatio-Temporal Encoding Module (LMSM) and CSIM.

\subsubsection{Local Multi-Scale Spatio-Temporal Encoding Module}
\label{Local Multi-Scale Spatio-Temporal Encoding Module}

Physiological signals typically exhibit pronounced multi-scale temporal characteristics, where different time scales correspond to distinct neural activity patterns and frequency components, thus providing more comprehensive state representations. However, existing single-scale feature extraction methods fail to fully exploit such multi-scale information, often leading to the loss of critical cues and limited feature expressiveness. To address this, inspired by \cite{liu2024msvtnet}, we design LMSM to jointly model local multi-scale features of unimodal physiological signals in both temporal and spatial dimensions (Fig. \ref{fig2}(a)).

Specifically, this module consists of multiple parallel branches. Each branch first applies a one-dimensional convolution along the temporal dimension of the raw physiological signals. The kernel length varies across branches, allowing the module to extract features at different temporal scales. Short kernels focus on capturing rapid variations over short time ranges (corresponding to relatively high-frequency components), while long kernels capture slower variations over longer time ranges (corresponding to relatively low-frequency components), thereby enabling comprehensive modeling of multi-scale temporal characteristics. Subsequently, a depthwise spatial convolution layer with a kernel size of $(C, 1)$ filters along the channel dimension to learn key spatial features. Afterward, average pooling is applied along the temporal dimension to downsample the signals from $K$ to $K^{\prime}$, reducing temporal resolution and computational cost. A depthwise temporal convolution is then employed on the compressed temporal scale to model temporal dependencies within a fixed time window, enabling the capture of more stable neural activity patterns. Finally, a second average pooling layer is applied to further compress the feature dimensions from $K^{\prime}$ to $K^{\prime\prime}$, yielding local spatio-temporal features representing information at different scales. Each branch independently outputs features at its corresponding scale, denoted as $\mathbf{f}_n$, where $n = 1, 2, \dots, N$ denotes the branch index and $N$ denotes the total number of branches, which can be formulated as:
\begin{equation}
\mathbf{f}_n
= P_2(\mathrm{DC}_t(P_1(\mathrm{DC}_s(\mathrm{TC}_n(T)))))
\in \mathbb{R}^{d \times 1 \times K^{\prime\prime}},
\end{equation}
where $\mathrm{TC}_n(\cdot)$ denotes the one-dimensional temporal convolution in the $n$-th branch, $\mathrm{DC}_s(\cdot)$ denotes the depthwise spatial convolution, $\mathrm{DC}_t(\cdot)$ denotes the depthwise temporal convolution, $P_1(\cdot)$ and $P_2(\cdot)$ represent the first and second average pooling operations, respectively, and $d$ and $K''$ denote the feature dimension and sequence length of the $n$-th branch, respectively.

\subsubsection{Cross-Scale Interaction Module}
\label{Cross-Scale Interaction Module}

Existing methods typically integrate features from different scales through summation or simple concatenation, which fails to sufficiently model cross-scale complementarity, causing the model to bias toward feature representations at a particular scale while overlooking important information from other receptive fields and limiting the collaborative representation of driver cognitive workload by multi-scale features. To address these limitations, we design CSIM to dynamically model interactions among features at different scales (Fig. \ref{fig2}(b)), enhancing the collaborative representation capability of multi-scale information and enabling more comprehensive and robust spatio-temporal feature modeling.

Specifically, the features from all branches are first transposed and concatenated to form a new feature sequence, $\mathbf{B}^\mathrm{in} = \mathrm{concat}[\mathbf{f}_1^{\top}, \mathbf{f}_2^{\top}, \dots, \mathbf{f}_N^{\top}] \in \mathbb{R}^{K'' \times N \times d}$. For each time step $k$, the features from all scale branches at the current time step are collected to construct the matrix $\mathbf{M}_k$:
\begin{equation}
\mathbf{M}_k=[\mathbf{f}_{1,k}^\top;\mathbf{f}_{2,k}^\top;\ldots;\mathbf{f}_{N,k}^\top]\in\mathbb{R}^{N\times d},
\end{equation}
where $\mathbf{f}_{n,k}^\top \in \mathbb{R}^{1 \times d}$ denotes the transposed feature of the $n$-th branch at the $k$-th time step.

Subsequently, multi-head self-attention is applied to the input matrix $\mathbf{M}_k$ at each time step. For each attention head, $\mathbf{M}_k$ is linearly projected into the query matrix $\mathbf{Q}_h$, key matrix $\mathbf{K}_h$, and value matrix $\mathbf{V}_h$, and the output is computed via scaled dot-product attention:
\begin{equation}
	\mathbf{M}_h^\mathrm{att}=\mathrm{Softmax}(\frac{\mathbf{Q}_h(\mathbf{K}_h)^\mathsf{T}}{\sqrt{d_H}})\mathbf{V}_h\in\mathbb{R}^{N\times d_H},
\label{eq5}
\end{equation}
where $h = 1, \dots, H$ denotes the index of the attention head, $H$ is the total number of attention heads, and the feature dimension of each attention head $d_H$ satisfies $d_H = d/H$. The dot products are scaled by $1/\sqrt{d_H}$ to improve model stability. The outputs of all attention heads are concatenated and linearly transformed, followed by residual connection and layer normalization with the input $\mathbf{M}_k$ to obtain the output $\mathbf{M}_k^\mathrm{out}$ for a single time step.
\begin{equation}
    \mathbf{M}_k^\mathrm{out}=\mathrm{LN}(\mathbf{M}_k+\mathrm{concat}[\mathbf{M}_1^\mathrm{att},...,\mathbf{M}_H^\mathrm{att}]\mathbf{W}^{o})\in\mathbb{R}^{N \times d},
\end{equation}
where $\mathrm{LN}(\cdot)$ denotes the layer normalization operation, and $\mathbf{W}^{o} \in \mathbb{R}^{d \times d}$ is the weight matrix for the linear transformation. Applying the above process to all time steps yields the output feature sequence $\mathbf{B}^\mathrm{out}$:
\begin{equation}
\mathbf{B}^\mathrm{out}=[\mathbf{M}^\mathrm{out}_1,\mathbf{M}^\mathrm{out}_2,\ldots,\mathbf{M}^\mathrm{out}_{K''}]
\in\mathbb{R}^{K''\times N\times d},
\end{equation}
where $\mathbf{B}_n^\mathrm{out}=\mathbf{B}^\mathrm{out}[:,n,:]\in\mathbb{R}^{K''\times d}$
denotes the feature sequence of the $n$-th branch after the time-step-wise attention operation.

Currently, the output feature sequence $\mathbf{B}^\mathrm{out}$ has achieved preliminary interactions among features at different scales. However, two types of differences in physiological signals still affect the interaction effectiveness among multi-scale features. On the one hand, different input samples exhibit different dependencies on temporal scales for cognitive workload-related information. For example, some samples show more drastic cognitive state variations and rely more on dynamic features at short temporal scales, while others exhibit smoother variation trends and depend more on long-range temporal patterns. As a result, the importance of features at different scales varies dynamically across input samples. On the other hand, different physiological modalities also exhibit different preferences for scale receptive fields. For example, EEG usually focuses more on rapid neural activity variations at short temporal scales, whereas EDA is more likely to reflect slow physiological responses over longer temporal ranges.

To address these issues, we design a Dual-Granularity Adaptive Scale Weighting (DGASW) strategy to dynamically model interactions among multi-scale features at both the sample and modality levels, thereby further enhancing the collaborative representation capability of CSIM for cognitive workload-related multi-scale information (Fig. \ref{fig2}). Specifically, DGASW first applies global average pooling to $\mathbf{B}^\mathrm{out}$ along the temporal dimension to obtain the feature sequence $\mathbf{S}^\mathrm{in} \in \mathbb{R}^{N \times d}$. The feature sequence $\mathbf{S}^\mathrm{in}$ is then fed into a Gated Unit to generate the sample-level weights $\mathbf{w}^\mathrm{s}$ for each branch:
\begin{equation}
\mathbf{w}^{\mathrm{s}}
= \mathrm{Softmax}\bigl(
\mathrm{GELU}(\mathbf{S}^{\mathrm{in}}\mathbf{W}_1+\mathbf{b}_1)
\mathbf{W}_2+\mathbf{b}_2
\bigr)
\in \mathbb{R}^{N\times 1},
\end{equation}
where $\mathbf{W}_1$, $\mathbf{b}_1$, $\mathbf{W}_2$, and $\mathbf{b}_2$ denote the parameters of the linear layers, and $\mathrm{GELU}(\cdot)$ denotes the activation function. Softmax is applied across the $N$ branches. $w^\mathrm{s}_n$ denotes the sample-level weight of the $n$-th branch. The sample-level weights dynamically adjust the importance of different temporal scales according to the features of the current input sample to accommodate variations across samples.

Meanwhile, a set of learnable parameters $\boldsymbol{\theta}^\mathrm{m} \in \mathbb{R}^{N \times 1}$ independent of the input samples is introduced and optimized during training. The modality-level weights are obtained as $\mathbf{w}^\mathrm{m}=\mathrm{Softmax}(\boldsymbol{\theta}^\mathrm{m})$ to capture the overall temporal scale preferences of different physiological modalities. These weights can be regarded as modality-specific scale priors learned from the training data and are shared across all samples of the same modality. No specific scale prior is predefined for any modality before training. The raw learnable parameters are not subject to non-negativity constraints and can take positive, zero, or negative values. After Softmax normalization, the modality-level weights are all positive and sum to 1 across temporal scales. $w^\mathrm{m}_n$ denotes the modality-level weight of the $n$-th branch. The sample-level weights and modality-level weights are multiplied element-wise and normalized to obtain the joint weights $\mathbf{w}^\mathrm{c} \in \mathbb{R}^{N\times1}$. The joint weights enable the model to account for variations across samples while preserving the overall scale preferences of each modality. The joint weight $w^c_n$ for the $n$-th branch is computed as follows:
\begin{equation}
w^\mathrm{c}_n=\frac{w^\mathrm{s}_n \cdot w^\mathrm{m}_n}{\sum_{j=1}^{N}(w_j^{\mathrm{s}}\cdot w_j^{\mathrm{m}})+\epsilon},
\end{equation}
where $\epsilon = 1 \times 10^{-8}$ is introduced to prevent the denominator from being zero. Finally, the joint weights $\mathbf{w}^\mathrm{c}$ are used to reweight the branch features in $\mathbf{B}^\mathrm{out}$, and the reweighted features are concatenated along the feature dimension at each time step, yielding the output feature sequence $\mathbf{B}^\mathrm{W}$ of CSIM, namely the final feature sequence produced by GL-STFB for the corresponding modality:
\begin{equation}
\mathbf{B}^\mathrm{W}=\mathrm{concat}[w^\mathrm{c}_1\cdot \mathbf{B}_1^\mathrm{out},...,w^\mathrm{c}_N\cdot \mathbf{B}_N^\mathrm{out}]\in\mathbb{R}^{K^{\prime\prime}\times Nd}.
\end{equation}

\begin{figure*}
	\centering
	\includegraphics[width=\textwidth]{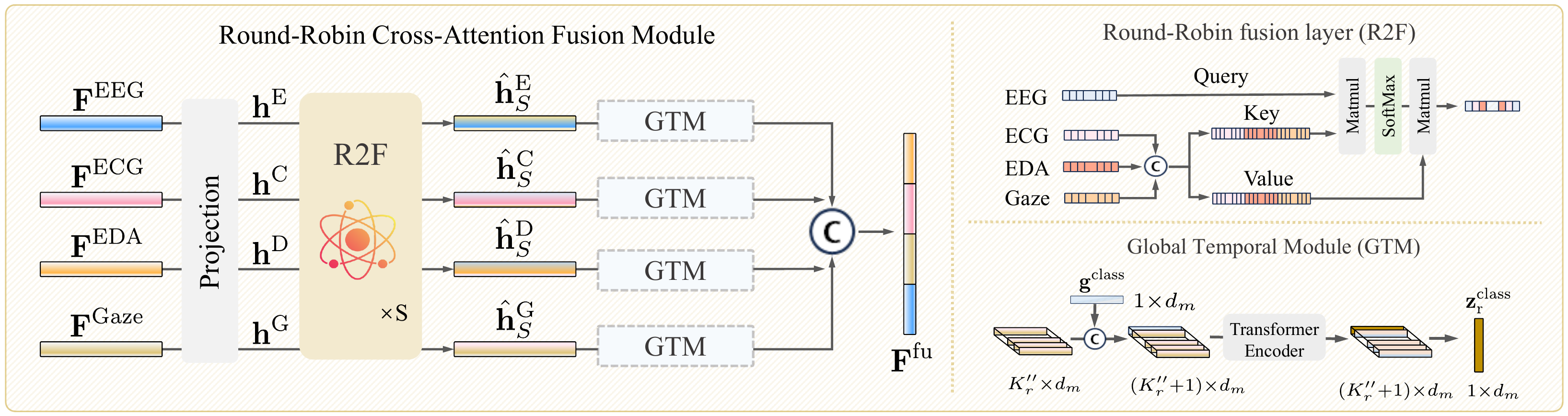}
	\caption{Algorithmic workflow of RCFM.}
	\label{fig3}
\end{figure*}

\subsection{RCFM}
\label{RCRM}
Temporal asynchrony among multimodal physiological signals severely limits effective cross-modal information fusion. To address this issue, we propose RCFM (Fig. \ref{fig3}), which performs round-robin cross-attention across different modalities to achieve cross-modal selection and alignment of cognitive workload-related key information, thereby enhancing complementary feature fusion among different modalities. Specifically, RCFM first projects the spatio-temporal features produced by GL-STFB for different modalities $(\mathbf{F}^\mathrm{EEG}$, $\mathbf{F}^\mathrm{ECG}$, $\mathbf{F}^\mathrm{EDA}$, $\mathbf{F}^\mathrm{Gaze})$ into a unified feature dimension $d_m$:
\begin{equation}
\begin{aligned}
\mathbf{h}^{\mathrm{E}} &= \mathbf{F}^{\mathrm{EEG}}\mathbf{W}_{p,1} + \mathbf{b}_{p,1},\\
\mathbf{h}^{\mathrm{C}} &= \mathbf{F}^{\mathrm{ECG}}\mathbf{W}_{p,2} + \mathbf{b}_{p,2},\\
\mathbf{h}^{\mathrm{D}} &= \mathbf{F}^{\mathrm{EDA}}\mathbf{W}_{p,3} + \mathbf{b}_{p,3},\\
\mathbf{h}^{\mathrm{G}} &= \mathbf{F}^{\mathrm{Gaze}}\mathbf{W}_{p,4} + \mathbf{b}_{p,4},
\end{aligned}
\end{equation}
where $(\mathbf{W}_{p,u}, \mathbf{b}_{p,u})$, $u \in \{1,2,3,4\}$, denote the parameters of the linear projection layers, and $\mathbf{h}^{\mathrm{r}} \in \mathbb{R}^{K_r^{\prime\prime} \times d_m}$, $r \in \{\mathrm{E},\mathrm{C},\mathrm{D},\mathrm{G}\}$, denote the features of the four modalities (i.e., EEG, ECG, EDA, and gaze), respectively. $K_r^{\prime\prime}$ corresponds to the temporal dimension of the features for modality $r$. Subsequently, each modality feature is sequentially treated as the query, while the remaining modality features are used as the keys and values for cross-attention, thereby dynamically selecting and aligning complementary information related to the query modality across all time steps of the other modalities. Taking the EEG modality feature $\mathbf{h}^{\mathrm{E}}$ as the query as an example, the query matrix is defined as $\mathbf{Q}^{\mathrm{E}}=\mathbf{h}^{\mathrm{E}}\in\mathbb{R}^{K_{\mathrm{E}}^{\prime\prime} \times d_m}$, while the keys and values are constructed by concatenating the feature sequences from the other three modalities along the temporal dimension:
\begin{equation}
\mathbf{K}^\mathrm{E}=\mathrm{concat}[\mathbf{h}^\mathrm{C},\mathbf{h}^\mathrm{D},\mathbf{h}^\mathrm{G}], 
		\mathbf{V}^\mathrm{E}=\mathbf{K}^\mathrm{E}, 
\end{equation}
where $\mathbf{K}^{\mathrm{E}}, \mathbf{V}^{\mathrm{E}} \in \mathbb{R}^{(K_{\mathrm{C}}^{\prime\prime} + K_{\mathrm{D}}^{\prime\prime} + K_{\mathrm{G}}^{\prime\prime}) \times d_m}$ denote the key and value matrices, respectively.

The cross-attention adopts $m$ attention heads, where the feature dimension of each head is $d_h=d_m/m$. The attention computation for each head is formulated as follows:
\begin{equation}
\mathbf{F}^\mathrm{head}=\mathrm{Softmax}\left(\frac{(\mathbf{Q}^\mathrm{E}\mathbf{W}^q)(\mathbf{K}^\mathrm{E}\mathbf{W}^k)^\top}{\sqrt{d_h}}\right)(\mathbf{V}^\mathrm{E}\mathbf{W}^v),
\end{equation}
where $\mathbf{W}^q$, $\mathbf{W}^k$, and $\mathbf{W}^v \in \mathbb{R}^{d_m \times d_h}$ denote the projection matrices. The outputs of all attention heads are concatenated and projected back to the $d_m$-dimensional space. After residual connection and layer normalization, the fused EEG modality feature $\hat{\mathbf{h}}^\mathrm{E}\in\mathbb{R}^{K_{\mathrm{E}}^{\prime\prime} \times d_m}$ is obtained. Each row of the attention matrix corresponds to one EEG query time step and contains weights for all time steps of ECG, EDA, and gaze. The cross-attention operation can therefore assign higher weights to relevant features from these modalities even when they occur earlier or later than the query time step, thereby mitigating the effects of cross-modal temporal asynchrony on feature fusion. 

The above process is repeated by treating each modality as the query, yielding the fused features for each modality, namely $\hat{\mathbf{h}}^{\mathrm{E}} \in \mathbb{R}^{K_{\mathrm{E}}^{\prime\prime} \times d_m}$, $\hat{\mathbf{h}}^{\mathrm{C}} \in \mathbb{R}^{K_{\mathrm{C}}^{\prime\prime} \times d_m}$, $\hat{\mathbf{h}}^{\mathrm{D}} \in \mathbb{R}^{K_{\mathrm{D}}^{\prime\prime} \times d_m}$, and $\hat{\mathbf{h}}^{\mathrm{G}} \in \mathbb{R}^{K_{\mathrm{G}}^{\prime\prime} \times d_m}$. This process is defined as a round-robin fusion layer (R2F). A total of $S$ R2F layers are stacked, with the first layer taking the projected modality features as input and each subsequent layer taking the output of the preceding layer as input. In each R2F layer, all cross-attention operations use the same set of input features and are computed independently, so the query order only determines the execution sequence. After the final R2F layer, the fused features of the four modalities are $\hat{\mathbf{h}}_S^{\mathrm{E}}$, $\hat{\mathbf{h}}_S^{\mathrm{C}}$, $\hat{\mathbf{h}}_S^{\mathrm{D}}$, and $\hat{\mathbf{h}}_S^{\mathrm{G}}$, respectively. Subsequently, the fused features of each modality are passed through a corresponding global temporal module (GTM) to capture long-range global temporal dependencies.

Specifically, for each modality $r$, GTM first introduces a learnable class token $\mathbf{g}^{\mathrm{class}} \in \mathbb{R}^{1 \times d_m}$ at the beginning of the fused feature sequence $\hat{\mathbf{h}}_S^{\mathrm{r}}$. The class token interacts with features from all time steps during the subsequent encoding process to aggregate the global temporal feature representation of the entire sequence. The computation process is formulated as follows:
\begin{equation}
\mathbf{h}_{\mathrm{in}}^{\mathrm{r}}
= \mathrm{concat}[\mathbf{g}^{\mathrm{class}},\hat{\mathbf{h}}_S^{\mathrm{r}}] + p
\in \mathbb{R}^{(K_r^{\prime\prime}+1) \times d_m},
\end{equation}
where $p$ denotes the positional encoding. Subsequently, $\mathbf{h}_{\mathrm{in}}^{\mathrm{r}}$ is fed into the transformer encoder for global temporal modeling to obtain the output $\mathbf{h}_{\mathrm{out}}^{\mathrm{r}}$. Specifically, $\mathbf{z}_\mathrm{r}^{\mathrm{class}} \in \mathbb{R}^{1 \times d_m}$ denotes the first token in $\mathbf{h}_{\mathrm{out}}^{\mathrm{r}}$. This token is the feature representation of $\mathbf{g}^{\mathrm{class}}$ after global temporal modeling and serves as the GTM output for modality $\mathrm{r}$.

The GTM outputs of the four modalities, $\mathbf{z}_{\mathrm{E}}^{\mathrm{class}}$, $\mathbf{z}_{\mathrm{C}}^{\mathrm{class}}$, $\mathbf{z}_{\mathrm{D}}^{\mathrm{class}}$, and $\mathbf{z}_{\mathrm{G}}^{\mathrm{class}}$, are concatenated, followed by flattening operations to obtain the final fused feature $\mathbf{F}^{\mathrm{fu}}$. The computation process is formulated as follows:
\begin{equation}
\mathbf{F}^{\mathrm{fu}}
= \mathrm{Flt}\bigl(\mathrm{concat}[
\mathbf{z}_{\mathrm{E}}^{\mathrm{class}},
\mathbf{z}_{\mathrm{C}}^{\mathrm{class}},
\mathbf{z}_{\mathrm{D}}^{\mathrm{class}},
\mathbf{z}_{\mathrm{G}}^{\mathrm{class}}]\bigr)
\in \mathbb{R}^{1 \times 4d_m},
\end{equation}
where $\mathrm{Flt}(\cdot)$ denotes the flattening operation. Through multiple round-robin cross-attention operations, each modality can sufficiently select and align cognitive workload-related key features from other modalities, thereby providing more accurate and robust discriminative information for subsequent cognitive workload recognition.

\section{Experiments}
We conduct extensive experiments on three public benchmark datasets, CL-Drive, CLARE, and ADABase, to validate the effectiveness of the proposed AMPF-Net. In this section, we first introduce the three datasets in terms of experimental settings, data acquisition, and annotation (Section \ref{Dataset}), followed by the data preprocessing procedures (Section \ref{Data Preprocessing}), the evaluation protocols and metrics (Section \ref{Evaluation Protocols and Metrics}), and the training details (Section \ref{Training Details}). Subsequently, we compare AMPF-Net with state-of-the-art methods on all three datasets (Section \ref{Comparison with the State-of-the-Art}) and conduct a series of ablation studies to analyze the contributions of key components in the proposed model (Section \ref{Ablation Experiment}). Finally, we analyze the computational efficiency (Section \ref{Computational efficiency analysis}) and robustness (Section \ref{Robustness Analysis}) of AMPF-Net to assess its deployment potential in real-world driving scenarios.

\subsection{Dataset}
\label{Dataset}

\subsubsection{CL‑Drive}
\label{CL‑Drive}
\begin{figure}
	\centering
	\includegraphics[width=\columnwidth]{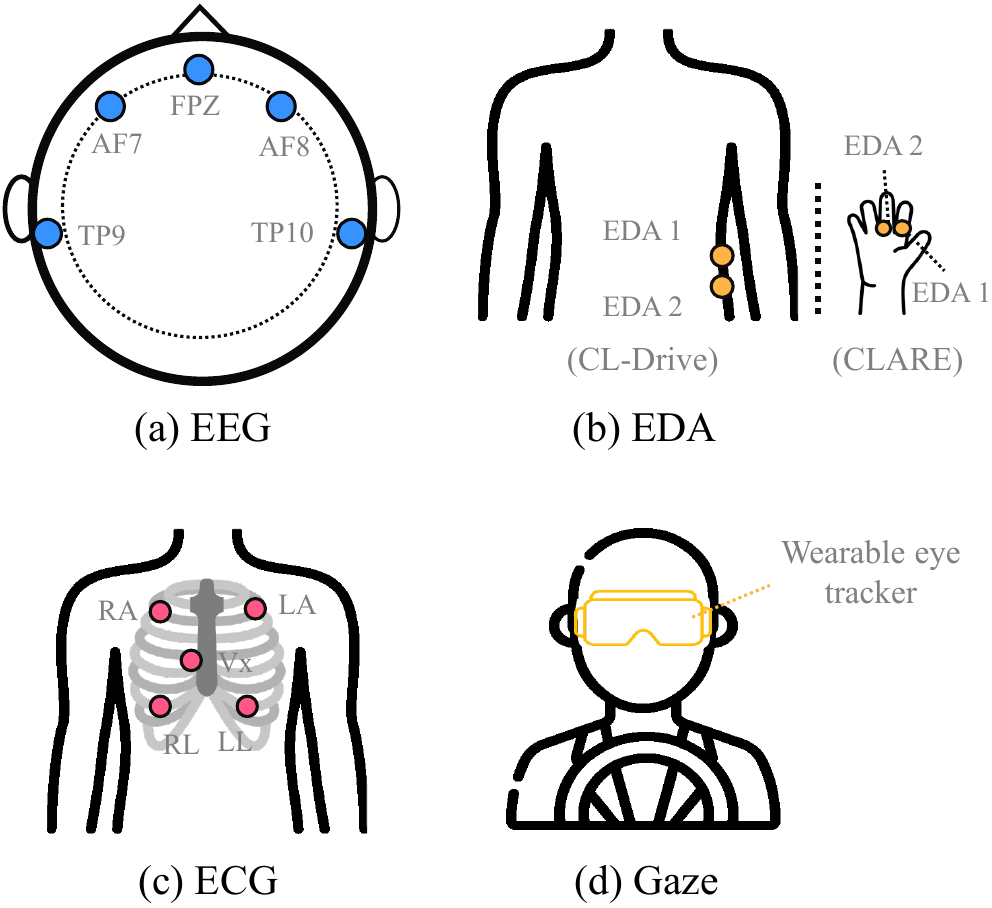}
	\caption{Visualization of the sensor placement for the four physiological signal modalities (EEG, ECG, EDA, and Gaze) in the CL-Drive and CLARE datasets.}
	\label{fig4}
\end{figure}

The CL-Drive \cite{angkan2024multimodal} dataset was released in 2024 and was collected from 21 participants using a high-fidelity driving simulator. During data collection, participants performed simulated driving tasks across nine types of complex driving scenarios, including highway driving, night driving, snowy road conditions, continuous turning, narrow road navigation, and three-point turns, with each scenario lasting approximately 3 minutes. The collected multimodal signals include EEG, ECG, EDA, and gaze tracking. Cognitive load labels were obtained through participants’ subjective self-reports. In each driving scenario, an audio cue prompted participants every 10 seconds to verbally rate their cognitive load on the nine-point PAAS scale. A researcher recorded these ratings as the cognitive load labels. A total of four types of sensors were used in the CL-Drive data acquisition, with detailed configurations as follows:

\textbf{EEG}: EEG signals were acquired using a Muse S headband at a sampling rate of 256 Hz. The device provides four electrode channels located at AF7 and AF8 (frontal region), and TP9 and TP10 (temporal region), with Fpz serving as the reference electrode (Fig. \ref{fig4}(a)).

\textbf{EDA}: EDA signals were also recorded using a Shimmer wearable device at a sampling rate of 128 Hz. Two electrode patches were placed on the left abdomen to measure skin conductance changes, reflecting the activation of the sympathetic nervous system (Fig. \ref{fig4}(b)).

\textbf{ECG}: ECG signals were collected using a Shimmer wearable sensor at a sampling rate of 512 Hz. Five standard pre-gelled electrodes labeled LA, RA, LL, RL, and Vx were used to record ECG signals from the chest and abdomen, with Vx positioned just to the right of the sternum (Fig. \ref{fig4}(c)).

\textbf{Gaze}: Eye-tracking data were captured using a Tobii eye tracker at a sampling rate of 50 Hz. The recorded data include gaze points, saccades, blinks, and pupil diameter for both eyes (Fig. \ref{fig4}(d)).

\subsubsection{CLARE}
\label{CLARE}

The CLARE dataset \cite{bhatti2025clare} was collected from 24 participants using a standardized multi-task cognitive workload induction platform. During data collection, participants performed MATB-II tasks involving system monitoring, tracking, communications, and resource management. Each participant completed four 9-minute sessions, each comprising nine 1-minute segments with varying task complexity. The collected multimodal signals include EEG, ECG, EDA, and gaze tracking.

The data acquisition protocol, sensor configuration, and cognitive load annotation strategy of the CLARE dataset are largely consistent with those of CL-Drive. The same sensor types and sampling rates were adopted. An audio cue prompted participants every 10 seconds to verbally rate their cognitive load on the nine-point PAAS scale, and their reported scores were used as ground-truth labels. The primary difference lies in the placement of the EDA electrodes: in CL-Drive, electrodes were attached to the left abdomen of the participant, whereas in CLARE, finger-mounted electrodes were used, positioned on the index and middle fingers of the dominant hand (Fig. \ref{fig4}(b)), with the electronic module worn via a wristband.

\subsubsection{ADABase}
\label{ADABase}
The ADABase dataset \cite{oppelt2022adabase} was released in 2022. The research team collected data from 51 participants in a driving simulator and made data from 30 of them publicly available. In this study, we use data from the k-drive experiment in ADABase. The experiment was conducted in a simulated semi-automated driving environment, in which the simulator automatically controlled the vehicle's steering, acceleration, braking, and gear shifting. Participants observed the vehicle's behavior and reported designated driving events by pressing buttons on the steering wheel. The experiment comprised three tasks of increasing difficulty, elevating participants' cognitive load by progressively increasing the types of driving events to be identified. Furthermore, a non-driving task of operating a music application was introduced in the latter two tasks to further increase participants' cognitive load. The dataset contains physiological recordings such as ECG, EDA, EMG, and RESP. These signals were acquired using a BIOPAC MP160 system at an original sampling rate of 2000~Hz and are provided in the public dataset at 1000~Hz.

\subsection{Data preprocessing}
\label{Data Preprocessing}

\textbf{CL-Drive}: For the CL-Drive dataset, we follow the original study \cite{angkan2024multimodal} in categorizing PAAS scores of 1-4 as low cognitive workload (class 0) and scores of 5-9 as high cognitive workload (class 1). Subsequently, 10-second temporal samples are constructed to align with the corresponding labels.

Next, missing data are handled as follows: short missing segments are imputed using interpolation, whereas samples containing continuous missing data exceeding 2 seconds are discarded. Only 10-second time windows with complete EEG, ECG, EDA, and gaze signals are retained to ensure strict temporal alignment across modalities.

Afterward, valid signal channels from each modality are selected and preprocessed. Specifically, EEG signals are filtered using a 0.4-75 Hz band-pass filter and a 60 Hz notch filter; EDA signals are processed with a 0.05-3 Hz band-pass filter; ECG signals are filtered using a 5-15 Hz band-pass filter; and for gaze, four continuous feature channels are retained, including left and right pupil size, gaze velocity, and acceleration. Blink artifacts are corrected using interpolation.

Finally, z-score normalization is applied to all channels to eliminate scale differences. After preprocessing, a total of 2,618 valid samples with four-modality alignment are obtained.

\textbf{CLARE}: For the CLARE dataset, we adopt the same preprocessing strategy as for CL-Drive, with the only modification being that the EEG band-pass filter is adjusted to 0.4-128 Hz while retaining the 60 Hz notch filter. All other steps, including missing data handling, multimodal intersection-based alignment, modality-specific filtering, and per-window z-score normalization, remain identical. After preprocessing, a total of 2,700 valid samples with four-modality alignment are obtained.

\textbf{ADABase}: For the ADABase dataset, we select four physiological modalities with relatively complete recordings, namely ECG, EDA, EMG, and RESP. Using the original study \cite{oppelt2022adabase} as a reference, we label the baseline phases, including rest, observation of simulated driving, and familiarization with the music application, as low cognitive workload (class 0). We label the formal testing phases at all three task difficulty levels as high cognitive workload (class 1).

We apply the same preprocessing pipeline to all modalities. First, we perform forward-backward filtering with a notch filter with a quality factor of $Q=30$ to suppress power-line interference. Next, we use polyphase resampling to downsample the signals with anti-aliasing. Finally, we apply z-score normalization separately to each channel of each modality for each participant.

We then construct temporal samples within each cognitive workload level using a window length of 60~s. To address noise or electrode detachment affecting the ECG leads of some participants, we assess the two ECG signals in each sample separately using the ECG quality assessment method proposed by Zhao et al. \cite{zhao2018sqi}, which is based on multiple signal quality indices (SQIs). We retain the higher-quality signal for each sample. After preprocessing, we obtain 4,516 samples containing all four modalities.

\subsection{Evaluation protocols and metrics}
\label{Evaluation Protocols and Metrics}

We follow the evaluation protocol adopted in previous studies, where 10-fold cross-validation and leave-one-subject-out (LOSO) cross-validation are employed on all three datasets to validate the proposed AMPF-Net. Specifically, in 10-fold cross-validation, the entire dataset is randomly partitioned into ten mutually exclusive subsets of approximately equal size. In each iteration, nine subsets are used as the training set for model parameter updating, while the remaining subset is used as the test set for performance evaluation. This process is repeated until each subset has been used once as the test set, resulting in ten evaluation results, which are then averaged to obtain the final performance. This evaluation protocol effectively reduces the variance of model evaluation, leading to more stable and reliable performance results.

In LOSO, all samples from one subject are held out as the test set in each fold, and the samples from the remaining subjects are used to train the model. This process is repeated until each subject has served once as the test subject. Thus, the number of folds equals the total number of subjects in the dataset. Performance metrics are computed in each fold using the samples from the corresponding test subject, and the final performance is obtained by averaging the metrics across folds. This evaluation protocol splits the data into training and test sets at the subject level in each fold, thereby assessing the model's ability to recognize cognitive workload in unseen subjects.

Based on the above evaluation protocols, we adopt the average accuracy ($\mathrm{Acc}$) and average F1-score ($\mathrm{F1}$) across the test folds of each protocol as the evaluation metrics. Among them, $\mathrm{Acc}$ measures the proportion of correctly classified samples by the model, and its formulation for a single test fold is given as follows:
\begin{equation}
\mathrm{Acc}_k=\frac{1}{N_k}\sum_{i=1}^{N_k}f\left(\hat{y}_i=y_i\right),
\end{equation}
where $N_k$ denotes the total number of samples in the test set of the $k$-th fold, $\hat{y}_i$ and $y_i$ represent the predicted label and the ground-truth label of the $i$-th sample, respectively, and $f(\cdot)$ is the indicator function, which equals 1 if the prediction matches the ground truth and 0 otherwise. The average accuracy is defined as the arithmetic mean of the accuracies across all folds:
\begin{equation}
\mathrm{Acc}_{avg}=\frac{1}{N_{\mathrm{fold}}}
\sum_{k=1}^{N_{\mathrm{fold}}}\mathrm{Acc}_k,
\end{equation}
where $N_{\mathrm{fold}}$ denotes the total number of test folds. It is 10 for 10-fold cross-validation and equals the number of subjects in the dataset for LOSO.

\begin{table*}[t]
	\caption{Comparison of different methods on the CL-Drive dataset under 10-fold cross-validation. Values outside the parentheses denote the average accuracy ($\mathrm{Acc}_{avg}$), while those inside the parentheses denote the average F1-score ($\mathrm{F1}_{avg}$). The values following $\pm$ indicate the corresponding standard deviations across the ten folds. For methods without reported standard deviations, the original publications did not provide the corresponding statistics. CogRepLK denotes CogRepLKNet. \textsuperscript{f} indicates input as hand-crafted features, and \textsuperscript{r} indicates input as raw data. The highest results are marked in \textbf{bold}, while the second-highest results are marked with \underline{underlines}.}
	\label{tab:modalities}
	\centering
	\small
	\setlength{\tabcolsep}{1pt}
	
	\begin{tabularx}{\textwidth}{l *{8}{>{\centering\arraybackslash}X}}
		\toprule
		
		\multirow{3}{*}{\centering Models}
		& \multicolumn{4}{c}{Single / Dual Modalities}
		& \multicolumn{4}{c}{Multi Modalities} \\
		
		\cmidrule(lr){2-5} \cmidrule(lr){6-9}
		
		& \textbf{EEG} 
		& \textbf{EEG,ECG} 
		& \textbf{EEG,EDA} 
		& \textbf{EEG,Gaze} 
		& \makecell{\textbf{EEG,ECG} \\ \textbf{EDA}} 
		& \makecell{\textbf{EEG,ECG} \\ \textbf{Gaze}}
		& \makecell{\textbf{EEG,EDA} \\ \textbf{Gaze}} 
		& \makecell{\textbf{EEG,EDA} \\ \textbf{ECG,Gaze}} \\
		
		\midrule
		
		AB\textsuperscript{f}  
		& 67.17 (55.37) & 73.26 (68.43) & 71.09 (66.53) & 70.13 (61.29)
		& 73.84 (69.85) & 74.36 (69.75) & 73.36 (69.07) & 75.35 (71.80) \\[3pt]
		
		DT\textsuperscript{f}  
		& 65.31 (63.04) & 72.77 (71.15) & 69.61 (67.93) & 68.17 (66.48)
		& 73.02 (71.41) & 73.12 (71.52) & 72.39 (70.75) & 73.98 (72.40) \\[3pt]
		
		NB\textsuperscript{f}
		& 48.68 (46.54) & 51.80 (50.48) & 51.39 (49.97) & 49.95 (48.22)
		& 53.73 (52.87) & 52.46 (51.35) & 52.39 (51.23) & 54.42 (53.65) \\[3pt]
		
		KNN\textsuperscript{f} 
		& 70.61 (68.49) & 69.34 (67.40) & 71.78 (70.16) & 77.00 (74.65)
		& 70.64 (69.16) & 74.60 (71.97) & 77.72 (75.46) & 74.97 (72.50) \\[3pt]
		
		LDA\textsuperscript{f}
		& 66.83 (62.45) & 72.74 (70.65) & 71.19 (68.45) & 69.65 (66.24)
		& 74.73 (72.94) & 73.70 (71.61) & 72.95 (70.62) & 75.83 (74.04) \\[3pt]
		
		RF\textsuperscript{f}  
		& 77.41 (73.39) & 79.34 (76.27) & 79.48 (76.47) & 79.89 (76.31)
		& 81.26 (78.80) & 80.82 (77.94) & 80.65 (77.83) & 81.71 (79.23) \\[3pt]
		
		SVM\textsuperscript{f} 
		& 61.88 (38.29) & 62.08 (38.89) & 61.88 (38.29) & 63.46 (43.86)
		& 64.35 (46.59) & 71.54 (65.23) & 67.14 (54.32) & 73.70 (68.98) \\[3pt]
		
		XGB\textsuperscript{f} 
		& 77.38 (73.72) & \uline{82.95} (81.25) & 80.06 (77.67) & \uline{80.75} (78.06)
		& 82.61 (80.94) & 83.02 (81.22) & \uline{82.12} (\uline{80.08}) & \uline{83.67} (\uline{82.05}) \\[3pt]
		
		MLP\textsuperscript{f} 
		& 74.32 (72.36) & 74.22 (72.31) & 76.31 (74.02) & 75.18 (73.46)
		& 76.00 (74.54) & 75.83 (74.55) & 77.11 (75.47) & 77.69 (76.19) \\[3pt]
		
		VGG\textsuperscript{f}
		& 75.56 (73.21) & 77.57 (75.80) & 78.99 (76.94) & 78.78 (76.74)
		& 78.78 (77.22) & 78.82 (77.23) & 80.17 (78.39) & 80.66 (79.17) \\[3pt]
		
		ResNet\textsuperscript{f}
		& 69.38 (65.26) & 74.27 (71.48) & 71.74 (68.46) & 72.85 (69.15)
		& 75.49 (72.71) & 74.65 (71.83) & 73.61 (70.67) & 76.39 (74.28) \\[3pt]
		
		VGG\textsuperscript{r}
		& 63.83 (63.23) & 67.73 (66.97) & 66.95 (66.11) & 67.62 (66.95)
		& 70.12 (69.20) & 71.45 (70.50) & 71.76 (71.07) & 73.87 (73.00) \\[3pt]
		
		ResNet\textsuperscript{r}
		& 61.95 (59.75) & 64.49 (62.14) & 60.90 (57.45) & 66.68 (64.85)
		& 64.41 (62.82) & 70.04 (67.69) & 68.71 (66.37) & 69.96 (67.04) \\[3pt]
		
		\multirow{2}{*}{\centering CTNet\textsuperscript{r}}
		& 75.55$\pm$2.83 (74.34$\pm$2.80) 
		& 78.00$\pm$2.68 (76.80$\pm$2.74)
		& 73.57$\pm$2.94 (72.23$\pm$2.81) 
		& 73.26$\pm$2.47 (72.02$\pm$2.69)
		& 76.36$\pm$2.94 (74.74$\pm$3.30) 
		& 77.16$\pm$1.90 (75.98$\pm$1.95)
		& 74.52$\pm$2.24 (73.30$\pm$2.47) 
		& 75.40$\pm$2.61 (74.37$\pm$2.67) \\[15pt]

        \multirow{2}{*}{\centering MSVTNet\textsuperscript{r}}
		& \uline{79.49}$\pm$2.23 (\uline{78.52}$\pm$2.22) 
		& 82.85$\pm$2.60 (\uline{82.02}$\pm$2.81)
		& \uline{80.37}$\pm$2.74 (\uline{79.45}$\pm$2.86) 
		& 80.29$\pm$2.49 (\uline{79.47}$\pm$2.56)
		& \uline{83.65}$\pm$2.93 (\uline{82.89}$\pm$3.10) 
		& \uline{83.42}$\pm$2.00 (\uline{82.86}$\pm$2.00)
		& 80.83$\pm$2.32 (79.98$\pm$2.31) 
		& 82.62$\pm$2.57 (81.90$\pm$2.80) \\[15pt]
        
		\multirow{2}{*}{\centering SSTDPN\textsuperscript{r}}
		& 74.71$\pm$2.43 (73.40$\pm$2.52) 
		& 75.71$\pm$1.95 (74.39$\pm$1.86)
		& 73.91$\pm$3.08 (72.83$\pm$2.78) 
		& 75.78$\pm$1.93 (74.49$\pm$1.88)
		& 73.41$\pm$5.02 (69.96$\pm$11.58) 
		& 75.82$\pm$2.85 (74.71$\pm$2.80)
		& 75.44$\pm$2.50 (73.80$\pm$2.88) 
		& 74.83$\pm$2.82 (73.29$\pm$2.73) \\[15pt]

        \multirow{2}{*}{\centering UniPhyNet\textsuperscript{r}}
        & 73.11$\pm$2.28 (71.51$\pm$2.12)
        & 78.30$\pm$1.46 (76.92$\pm$1.58)
        & 66.96$\pm$3.48 (65.95$\pm$3.51)
        & 70.01$\pm$2.67 (68.42$\pm$3.17)
        & 77.43$\pm$3.04 (75.82$\pm$3.46)
        & 76.70$\pm$2.81 (75.50$\pm$3.02)
        & 69.63$\pm$1.92 (68.23$\pm$2.18)
        & 75.90$\pm$1.55 (74.52$\pm$1.74) \\[15pt]
    
        \multirow{2}{*}{\centering CogRepLK\textsuperscript{r}}
        & 79.15$\pm$2.59 (77.98$\pm$2.65)
        & 82.70$\pm$2.22 (81.94$\pm$2.34)
        & 78.27$\pm$1.41 (77.36$\pm$1.59)
        & 79.22$\pm$2.15 (78.22$\pm$2.11)
        & 82.16$\pm$2.85 (81.34$\pm$2.76)
        & 80.37$\pm$2.14 (79.46$\pm$2.05)
        & 79.53$\pm$1.73 (78.23$\pm$1.75)
        & 82.09$\pm$2.69 (81.15$\pm$2.51) \\
		
		\midrule
		
		\multirow{2}{*}{\centering \textbf{Ours\textsuperscript{r}}}
		& \textbf{81.82}$\pm$1.93 (\textbf{80.84}$\pm$2.02)
		& \textbf{85.48}$\pm$1.19 (\textbf{84.97}$\pm$1.26)
		& \textbf{81.55}$\pm$2.12 (\textbf{80.68}$\pm$2.17)
		& \textbf{82.39}$\pm$1.33 (\textbf{81.41}$\pm$1.25)
		& \textbf{84.41}$\pm$1.72 (\textbf{83.77}$\pm$1.81)
		& \textbf{85.06}$\pm$1.32 (\textbf{84.43}$\pm$1.46)
		& \textbf{82.58}$\pm$2.10 (\textbf{81.79}$\pm$2.04)
		& \textbf{86.36}$\pm$1.69 (\textbf{85.77}$\pm$1.82) \\
		
		\bottomrule
	\end{tabularx}
\end{table*}

\begin{table*}[t]
	\caption{Comparison of different methods on the CLARE dataset under 10-fold cross-validation.}
	\label{tab:models}
	\centering
	\fontsize{8.5}{11}\selectfont
	\setlength{\tabcolsep}{0pt}
	
	\begin{tabularx}{\textwidth}{
			l 
			*{5}{>{\hsize=0.7\hsize\centering\arraybackslash}X} 
			*{6}{>{\hsize=1.25\hsize\centering\arraybackslash}X}
		}
		\toprule
		
		\multirow{2}{*}{\centering Modalities}
		& \multicolumn{11}{c}{Models} \\
		
		\cmidrule(lr){2-12}
		
		& LGBM\textsuperscript{f}  
		& LDA\textsuperscript{f}  
		& RF\textsuperscript{f}  
		& SVM\textsuperscript{f}  
		& XGB\textsuperscript{f} 
		& CTNet\textsuperscript{r}
		& SSTDPN\textsuperscript{r}
		& MSVTNet\textsuperscript{r}
		& UniPhyNet\textsuperscript{r}
		& CogRepLK\textsuperscript{r}
		& \textbf{Ours}\textsuperscript{r} \\
		
		\midrule
		
		\multirow{2}{*}{\centering \textbf{ECG}} 
		& 66.71 (66.27) & 60.49 (57.62) & 68.28 (67.38)
		& 64.20 (63.83) & 66.68 (65.26)
		& 75.44$\pm$1.46 (65.43$\pm$4.05) & 75.56$\pm$2.15 (63.21$\pm$6.30) & 74.30$\pm$3.26 (71.93$\pm$3.75) & 76.19$\pm$2.49 (72.06$\pm$2.66) & \uline{76.52}$\pm$3.72 (\uline{72.58}$\pm$3.79) & \textbf{77.30}$\pm$2.60 (\textbf{74.53}$\pm$3.06) \\[15pt]
		
		\multirow{2}{*}{\centering \textbf{EDA}} 
		& 70.18 (\uline{69.64}) & 63.52 (61.65) & \uline{71.98} (\textbf{70.93})
		& 65.59 (65.00) & 69.33 (68.06)
		& 71.11$\pm$0.70 (45.11$\pm$4.28) & 71.04$\pm$0.95 (44.63$\pm$4.41) & 70.44$\pm$0.16 (41.33$\pm$0.05) & 64.67$\pm$2.18 (56.12$\pm$2.39) & 67.63$\pm$5.98 (44.77$\pm$5.86) & \textbf{72.00}$\pm$0.82 (54.44$\pm$3.03) \\[15pt]
		
		\multirow{2}{*}{\centering \textbf{EEG}} 
		& 69.94 (69.42) & 64.30 (63.02) & 71.85 (71.02)
		& 69.09 (68.67) & 69.91 (69.00)
		& 74.22$\pm$2.63 (57.58$\pm$9.58) & 72.30$\pm$1.79 (56.89$\pm$8.66) & 75.93$\pm$2.71 (70.98$\pm$3.34) & 69.00$\pm$2.88 (62.46$\pm$3.04) & \uline{76.19}$\pm$4.74 (\uline{72.25}$\pm$3.94) & \textbf{78.26}$\pm$2.03 (\textbf{74.62}$\pm$2.62) \\[15pt]
		
		\multirow{2}{*}{\centering \textbf{Gaze}} 
		& 67.97 (\uline{67.45}) & 62.39 (60.11) & 69.70 (\textbf{68.66})
		& 65.83 (65.51) & 67.80 (66.72)
		& 71.96$\pm$1.12 (49.82$\pm$4.97) & 71.96$\pm$1.39 (50.27$\pm$7.10) & \uline{72.30}$\pm$1.84 (59.06$\pm$2.78) & 68.85$\pm$2.94 (61.10$\pm$2.87) & 67.30$\pm$5.00 (60.87$\pm$3.92) & \textbf{72.48}$\pm$2.68 (63.91$\pm$3.21) \\[15pt]
		
		\midrule
		
		\multirow{2}{*}{\centering \textbf{ECG,EDA}} 
		& 71.98 (71.56) & 64.37 (62.89) & 73.24 (72.51)
		& 69.30 (68.83) & 70.96 (70.15)
		& 74.37$\pm$3.13 (57.78$\pm$12.11) & 75.44$\pm$1.35 (64.03$\pm$3.61) & 75.37$\pm$3.31 (72.40$\pm$3.81) & \uline{76.19}$\pm$2.15 (71.54$\pm$2.89) & 75.85$\pm$4.16 (\uline{73.32}$\pm$3.72) & \textbf{76.41}$\pm$2.25 (\textbf{73.59}$\pm$2.24) \\[15pt]
		
		\multirow{2}{*}{\centering \textbf{ECG,EEG}} 
		& 70.18 (69.67) & 65.66 (64.59) & 72.53 (71.77)
		& 68.75 (68.33) & 69.30 (68.32)
		& 74.93$\pm$2.38 (62.53$\pm$8.86) & 75.59$\pm$1.67 (65.14$\pm$5.03) & 76.30$\pm$2.88 (73.21$\pm$3.55) & 73.11$\pm$2.02 (67.94$\pm$2.17) & \uline{77.67}$\pm$3.24 (\uline{73.81}$\pm$3.80) & \textbf{78.44}$\pm$2.47 (\textbf{75.30}$\pm$2.33) \\[15pt]
		
		\multirow{2}{*}{\centering \textbf{ECG,Gaze}} 
		& 70.38 (69.92) & 63.96 (62.71) & 71.00 (70.06)
		& 67.80 (67.33) & 70.59 (69.71)
		& 75.00$\pm$1.15 (62.94$\pm$2.83) & 75.85$\pm$2.52 (64.39$\pm$5.72) & \uline{76.70}$\pm$3.52 (\uline{72.88}$\pm$3.03) & 73.52$\pm$2.93 (68.44$\pm$3.48) & 75.19$\pm$3.56 (72.08$\pm$3.21) & \textbf{77.89}$\pm$2.12 (\textbf{74.27}$\pm$2.45) \\[15pt]
		
		\multirow{2}{*}{\centering \textbf{EDA,EEG}} 
		& 72.09 (71.63) & 65.35 (64.21) & 73.61 (\uline{72.85})
		& 68.86 (68.40) & 72.49 (71.65)
		& 71.67$\pm$1.61 (51.28$\pm$11.14) & 72.00$\pm$1.33 (55.49$\pm$10.52) & \uline{76.52}$\pm$3.00 (72.25$\pm$3.54) & 67.26$\pm$2.91 (59.14$\pm$2.81) & 75.93$\pm$3.62 (71.50$\pm$3.34) & \textbf{76.78}$\pm$1.85 (\textbf{73.07}$\pm$2.61) \\[15pt]
		
		\multirow{2}{*}{\centering \textbf{EDA,Gaze}} 
		& 72.32 (\uline{71.87}) & 65.45 (64.12) & \uline{74.40} (\textbf{73.65})
		& 68.85 (68.34) & 72.63 (71.83)
		& 70.19$\pm$2.02 (52.79$\pm$5.41) & 71.85$\pm$0.78 (53.30$\pm$7.03) & 68.37$\pm$4.05 (55.10$\pm$8.56) & 66.93$\pm$3.88 (59.64$\pm$3.81) & 69.04$\pm$3.57 (60.76$\pm$5.27) & \textbf{75.37}$\pm$2.72 (64.46$\pm$6.26) \\[15pt]
		
		\multirow{2}{*}{\centering \textbf{EEG,Gaze}} 
		& 71.71 (71.21) & 66.98 (66.08) & 73.65 (\uline{72.76})
		& 70.79 (70.40) & 71.40 (70.59)
		& 72.41$\pm$2.08 (54.33$\pm$11.14) & 73.00$\pm$1.41 (58.90$\pm$6.92) & \uline{75.81}$\pm$3.39 (72.10$\pm$3.41) & 67.48$\pm$3.16 (60.89$\pm$2.63) & 74.19$\pm$3.26 (70.47$\pm$2.74) & \textbf{76.11}$\pm$2.94 (\textbf{72.95}$\pm$2.98) \\[15pt]
		
		\midrule
		
		\multirow{2}{*}{\centering \makecell{\textbf{ECG,EDA} \\ \textbf{EEG}}} 
		& 72.90 (72.57) & 66.13 (65.07) & 73.65 (72.97)
		& 69.87 (69.43) & 72.53 (71.72)
		& 73.44$\pm$3.36 (54.27$\pm$12.98) & 74.96$\pm$1.90 (63.66$\pm$3.73) & 76.33$\pm$4.04 (72.92$\pm$4.20) & 72.96$\pm$2.96 (67.79$\pm$3.99) & \uline{78.59}$\pm$3.91 (\uline{74.91}$\pm$3.68) & \textbf{79.11}$\pm$3.05 (\textbf{76.28}$\pm$3.00) \\[15pt]
		
		\multirow{2}{*}{\centering \makecell{\textbf{ECG,EDA} \\ \textbf{Gaze}}}
		& 73.24 (\uline{72.86}) & 67.12 (66.04) & 74.53 (\textbf{73.85})
		& 70.96 (70.49) & 73.27 (72.54)
		& 72.63$\pm$3.21 (50.43$\pm$11.49) & 75.33$\pm$1.45 (64.76$\pm$5.08) & 74.78$\pm$4.71 (72.18$\pm$4.20) & \uline{75.89}$\pm$1.08 (70.60$\pm$1.56) & 75.11$\pm$2.88 (71.31$\pm$2.85) & \textbf{76.93}$\pm$1.53 (\textbf{73.85}$\pm$1.63) \\[15pt]
		
		\multirow{2}{*}{\centering \makecell{\textbf{ECG,EEG} \\ \textbf{Gaze}}}
		& 72.80 (72.34) & 67.56 (66.74) & 74.09 (73.26)
		& 71.13 (70.80) & 71.64 (70.85)
		& 74.33$\pm$2.28 (60.83$\pm$8.89) & 75.37$\pm$1.72 (62.18$\pm$5.86) & 76.30$\pm$4.11 (72.83$\pm$4.27) & 74.33$\pm$2.58 (69.84$\pm$2.87) & \uline{76.93}$\pm$3.77 (\uline{73.36}$\pm$4.31) & \textbf{78.78}$\pm$1.90 (\textbf{75.38}$\pm$2.25) \\[15pt]
		
		\multirow{2}{*}{\centering \makecell{\textbf{EDA,EEG} \\ \textbf{Gaze}}}
		& 73.58 (73.13) & 67.97 (67.13) & 75.18 (\uline{74.45})
		& 71.71 (71.26) & 74.50 (73.78)
		& 72.67$\pm$1.96 (56.19$\pm$9.07) & 72.89$\pm$1.55 (59.77$\pm$8.95) & \uline{77.37}$\pm$3.00 (72.41$\pm$4.26) & 68.59$\pm$2.42 (60.88$\pm$2.53) & 74.33$\pm$3.14 (70.13$\pm$2.23) & \textbf{78.30}$\pm$2.58 (\textbf{74.53}$\pm$2.98) \\[15pt]
		
		\midrule
		
		\multirow{2}{*}{\centering \makecell{\textbf{ECG,EDA} \\ \textbf{EEG,Gaze}}} 
		& 74.26 (73.83) & 68.24 (67.47) & 75.14 (74.47)
		& 72.05 (71.59) & 74.26 (73.60)
		& 73.56$\pm$3.11 (54.93$\pm$10.35) & 75.26$\pm$1.74 (65.15$\pm$4.70) & \uline{79.04}$\pm$3.70 (\uline{75.59}$\pm$3.63) & 73.48$\pm$3.51 (69.60$\pm$2.92) & 78.15$\pm$2.60 (74.36$\pm$3.52) & \textbf{79.33}$\pm$2.07 (\textbf{76.19}$\pm$2.14) \\[15pt]
		
		\bottomrule
	\end{tabularx}
\end{table*}

$\mathrm{F1}$ jointly considers precision and recall, providing a more comprehensive evaluation of model performance on imbalanced datasets. For a given class in a test fold, precision, recall, and F1-score are computed as
\begin{equation}
\mathrm{P}=\frac{\mathrm{TP}}{\mathrm{TP}+\mathrm{FP}}, \quad
\mathrm{R}=\frac{\mathrm{TP}}{\mathrm{TP}+\mathrm{FN}}, \quad
\mathrm{F1}=\frac{2\cdot\mathrm{P}\cdot\mathrm{R}}{\mathrm{P}+\mathrm{R}},
\end{equation}
where $\mathrm{P}$ and $\mathrm{R}$ denote precision and recall, respectively, and $\mathrm{TP}$, $\mathrm{FP}$, and $\mathrm{FN}$ represent the numbers of true positives, false positives, and false negatives, respectively. In each test fold $k$, classes 0 and 1 are treated as the positive class in turn, and their F1-scores are averaged to obtain the macro F1-score $\mathrm{F1}_k$. The average macro F1-score across all test folds is given by
\begin{equation}
\mathrm{F1}_{avg}=\frac{1}{N_{\mathrm{fold}}}
\sum_{k=1}^{N_{\mathrm{fold}}}\mathrm{F1}_k.
\end{equation}

\subsection{Training details}
\label{Training Details}

All experiments were conducted on a server equipped with four NVIDIA L40S GPUs (48~GB of GPU memory each) and two AMD EPYC 7J13 processors, running Ubuntu 20.04.6 LTS, Python 3.12.15, PyTorch 2.5.1, and CUDA 12.1.

Across all three datasets, the batch size was set to 256 for both training and testing. The model was trained for 150 epochs using the AdamW optimizer and a cosine annealing learning rate scheduler, with a gradient clipping threshold of 1.0. The model hyperparameters were set to $N=4$ (number of scales in LMSM), $H=2$ (number of attention heads in CSIM), $m=8$ (number of attention heads in RCFM), and $S=2$ (number of stacked R2F layers in RCFM). For CL-Drive and CLARE, the query order in R2F was EEG, ECG, EDA, and gaze. For ADABase, it was RESP, ECG, EDA, and EMG. For AMPF-Net and all reproduced deep learning baselines, the initial learning rate and weight decay were set to $5 \times 10^{-4}$ and $1 \times 10^{-3}$, respectively, across all three datasets under both evaluation protocols. No held-out test fold was used for hyperparameter tuning or model selection, including checkpoint selection.

\begin{table*}[t]
    \caption{Comparison of different methods on the ADABase dataset under 10-fold cross-validation.}
    \label{tab:adabase_models}
    \centering
    \small
    \setlength{\tabcolsep}{1pt}

    \begin{tabularx}{\textwidth}{l *{8}{>{\centering\arraybackslash}X}}
        \toprule

        \multirow{3}{*}{\centering Models}
        & \multicolumn{4}{c}{Single / Dual Modalities}
        & \multicolumn{4}{c}{Multi Modalities} \\

        \cmidrule(lr){2-5} \cmidrule(lr){6-9}

        & \textbf{ECG}
        & \textbf{ECG,EDA}
        & \textbf{ECG,EMG}
        & \textbf{ECG,RESP}
        & \makecell{\textbf{ECG,EDA} \\ \textbf{EMG}}
        & \makecell{\textbf{ECG,EDA} \\ \textbf{RESP}}
        & \makecell{\textbf{ECG,RESP} \\ \textbf{EMG}}
        & \makecell{\textbf{ECG,EDA} \\ \textbf{RESP,EMG}} \\

        \midrule

        \multirow{2}{*}{\centering CTNet}
        & 56.82$\pm$4.96 (56.54$\pm$4.93)
        & 68.56$\pm$8.48 (68.00$\pm$8.62)
        & 81.33$\pm$5.46 (\uline{81.23}$\pm$5.51)
        & 71.69$\pm$7.00 (\uline{71.17}$\pm$7.25)
        & 81.58$\pm$7.06 (81.38$\pm$7.10)
        & \uline{75.57}$\pm$7.63 (\uline{75.34}$\pm$7.86)
        & 80.44$\pm$6.00 (80.32$\pm$5.97)
        & 82.09$\pm$7.79 (82.01$\pm$7.77) \\[15pt]

        \multirow{2}{*}{\centering MSVTNet}
        & 59.06$\pm$5.76 (57.79$\pm$5.63)
        & 69.80$\pm$10.73 (68.82$\pm$11.33)
        & 78.54$\pm$8.61 (78.14$\pm$9.46)
        & \uline{71.93}$\pm$7.15 (71.15$\pm$8.06)
        & 80.53$\pm$8.03 (80.27$\pm$8.15)
        & 72.19$\pm$8.09 (71.33$\pm$8.76)
        & 79.13$\pm$7.20 (78.80$\pm$7.47)
        & 81.07$\pm$8.49 (80.76$\pm$8.94) \\[15pt]

        \multirow{2}{*}{\centering SSTDPN}
        & 55.41$\pm$3.71 (54.10$\pm$2.92)
        & 69.20$\pm$8.16 (68.93$\pm$8.16)
        & 80.12$\pm$5.30 (79.91$\pm$5.39)
        & 71.51$\pm$8.48 (69.98$\pm$11.96)
        & \uline{82.29}$\pm$6.26 (\uline{82.17}$\pm$6.34)
        & 75.28$\pm$4.80 (75.03$\pm$5.01)
        & 80.69$\pm$4.52 (80.37$\pm$4.73)
        & \uline{82.86}$\pm$6.13 (\uline{82.80}$\pm$6.11) \\[15pt]

        \multirow{2}{*}{\centering UniPhyNet}
        & \uline{59.94}$\pm$6.86 (\uline{59.06}$\pm$7.01)
        & 68.46$\pm$9.81 (67.96$\pm$9.99)
        & 78.90$\pm$7.75 (78.67$\pm$7.76)
        & 70.79$\pm$4.48 (70.35$\pm$4.45)
        & 79.56$\pm$7.19 (79.34$\pm$7.40)
        & 73.01$\pm$4.03 (72.65$\pm$4.13)
        & \uline{80.73}$\pm$7.28 (\uline{80.44}$\pm$7.69)
        & 80.14$\pm$4.96 (80.11$\pm$4.93) \\[15pt]

        \multirow{2}{*}{\centering CogRepLK}
        & 59.60$\pm$5.00 (58.90$\pm$5.14)
        & \uline{70.81}$\pm$7.77 (\uline{70.06}$\pm$8.29)
        & \uline{81.74}$\pm$5.16 (81.15$\pm$5.29)
        & 70.92$\pm$7.98 (70.55$\pm$8.35)
        & 81.24$\pm$6.98 (80.58$\pm$8.50)
        & 74.54$\pm$5.87 (74.32$\pm$5.79)
        & 80.15$\pm$7.94 (79.40$\pm$9.82)
        & 82.62$\pm$6.97 (82.13$\pm$7.90) \\

        \midrule

        \multirow{2}{*}{\centering \textbf{Ours}}
        & \textbf{61.29}$\pm$7.44 (\textbf{60.29}$\pm$7.96)
        & \textbf{72.07}$\pm$10.29 (\textbf{71.46}$\pm$10.76)
        & \textbf{82.07}$\pm$7.54 (\textbf{81.59}$\pm$8.51)
        & \textbf{72.40}$\pm$7.61 (\textbf{71.82}$\pm$7.71)
        & \textbf{82.63}$\pm$6.70 (\textbf{82.43}$\pm$7.03)
        & \textbf{75.74}$\pm$6.46 (\textbf{75.47}$\pm$6.57)
        & \textbf{81.32}$\pm$5.92 (\textbf{81.00}$\pm$6.46)
        & \textbf{83.37}$\pm$5.93 (\textbf{83.14}$\pm$6.22) \\

        \bottomrule
    \end{tabularx}
\end{table*}

\begin{table*}[t]
    \caption{Comparison of different methods on the CL-Drive, CLARE, and ADABase datasets using four modalities under LOSO cross-validation.}
    \label{tab:loso-four-modality}
    \centering
    \small
    \setlength{\tabcolsep}{4pt}
    \renewcommand{\arraystretch}{1.12}
    \begin{tabular*}{\linewidth}{@{\extracolsep{\fill}}l*{6}{>{\centering\arraybackslash}p{2.0cm}}@{}}
        \toprule
        \multirow[c]{2}{*}{Models}
        & \multicolumn{2}{c}{\textbf{CL-Drive}}
        & \multicolumn{2}{c}{\textbf{CLARE}}
        & \multicolumn{2}{c}{\textbf{ADABase}} \\
        \cmidrule(lr){2-3}
        \cmidrule(lr){4-5}
        \cmidrule(lr){6-7}
        & \textbf{$\mathrm{Acc}_{avg}$} & \textbf{$\mathrm{F1}_{avg}$}
        & \textbf{$\mathrm{Acc}_{avg}$} & \textbf{$\mathrm{F1}_{avg}$}
        & \textbf{$\mathrm{Acc}_{avg}$} & \textbf{$\mathrm{F1}_{avg}$} \\
        \midrule
        CTNet
        & 56.80 $\pm$ 14.40 & 49.06 $\pm$ 12.60
        & 53.79 $\pm$ 20.36 & 37.65 $\pm$ \phantom{0}9.61
        & 76.00 $\pm$ 11.62 & \underline{74.91} $\pm$ 13.32 \\
        MSVTNet
        & \underline{60.70} $\pm$ 19.29 & \underline{53.50} $\pm$ 17.71
        & 53.69 $\pm$ 22.30 & 39.13 $\pm$ 12.93
        & 70.03 $\pm$ 16.94 & 67.54 $\pm$ 19.91 \\
        SSTDPN
        & 58.64 $\pm$ 17.97 & 51.58 $\pm$ 14.74
        & \underline{58.19} $\pm$ 13.74 & \underline{42.98} $\pm$ \phantom{0}8.02
        & \underline{76.04} $\pm$ 14.48 & 74.22 $\pm$ 17.27 \\
        UniPhyNet
        & 54.31 $\pm$ 16.15 & 47.86 $\pm$ 13.08
        & 57.61 $\pm$ 19.31 & 40.04 $\pm$ \phantom{0}9.89
        & 74.09 $\pm$ 12.75 & 71.73 $\pm$ 16.09 \\
        CogRepLK
        & 56.75 $\pm$ 15.81 & 51.14 $\pm$ 13.74
        & 56.60 $\pm$ 18.42 & 42.28 $\pm$ 10.22
        & 73.80 $\pm$ 15.33 & 72.66 $\pm$ 16.44 \\
        \textbf{Ours}
        & \textbf{63.29} $\pm$ 17.71 & \textbf{54.04} $\pm$ 13.36
        & \textbf{63.50} $\pm$ 16.94 & \textbf{48.53} $\pm$ 15.26
        & \textbf{76.79} $\pm$ 12.56 & \textbf{75.17} $\pm$ 15.40 \\
        \bottomrule
    \end{tabular*}
\end{table*}

\subsection{Comparison with the state-of-the-art}
\label{Comparison with the State-of-the-Art}

Table \ref{tab:modalities} presents the comparison results of the proposed AMPF-Net with various state-of-the-art methods on the CL-Drive dataset under 10-fold cross-validation. According to the model inputs, the compared methods are divided into two categories.

The first category takes hand-crafted features extracted from raw multimodal data as input, such as power spectral density (PSD) and spectral entropy derived from EEG signals. The dimensionalities of the hand-crafted features for each modality are 40 for EEG, 53 for ECG, 30 for EDA, and 32 for gaze, respectively. This category includes traditional machine learning models, namely AdaBoost (AB), Decision Tree (DT), Naive Bayes (NB), K-Nearest Neighbor (KNN), Linear Discriminant Analysis (LDA), Random Forest (RF), Support Vector Machine (SVM), and Extreme Gradient Boosting (XGB), as well as three deep learning models, i.e., Multi-Layer Perceptron (MLP), VGG \cite{simonyan2014very}, and ResNet \cite{he2016deep}. The second category takes raw multimodal signals as input and performs end-to-end learning without manual feature engineering. This category mainly consists of deep learning models, including VGG, ResNet, and representative recent methods for physiological signal modeling such as MSVTNet (2024) \cite{liu2024msvtnet}, CTNet (2024) \cite{zhao2024ctnet}, SSTDPN (2025) \cite{han2025spatial}, UniPhyNet (2025) \cite{qiu2025uniphynet}, and CogRepLKNet (2026) \cite{shao2026exploring}. Following the adaptation approach used in CL-Drive~\cite{angkan2024multimodal}, we extended MSVTNet, CTNet, and SSTDPN, which were originally designed for unimodal inputs, to handle multimodal inputs. Specifically, we retained the original feature extraction architecture of each baseline, constructed a separate feature extraction branch for each input modality, and adjusted the input layer of each branch to match the number of channels in the corresponding modality. We then concatenated the branch outputs and integrated the multimodal features using a fusion module comprising four Transformer blocks. Finally, we fed the fused features into the cognitive workload classifier.

As shown in Table \ref{tab:modalities}, AMPF-Net achieves the best performance across single-modality, dual-modality, and multimodal settings, comprehensively outperforming existing methods. Specifically, when using EEG as the sole modality, AMPF-Net achieves an $\mathrm{Acc}_{avg}$ of 81.82\% and an $\mathrm{F1}_{avg}$ of 80.84\%, surpassing all other methods by 2.33\%-33.14\% ($\mathrm{Acc}_{avg}$) and 2.32\%-42.55\% ($\mathrm{F1}_{avg}$), respectively. These results demonstrate the effectiveness of the proposed GL-STFB in extracting informative features from physiological signals. With the incorporation of additional modalities, AMPF-Net continues to achieve the best results across the evaluated dual-, triple-, and four-modality settings. In particular, when all four modalities are fused, AMPF-Net outperforms all competing methods by 2.69\%-31.94\% ($\mathrm{Acc}_{avg}$) and 3.72\%-32.12\% ($\mathrm{F1}_{avg}$), further validating its effectiveness and highlighting its capability in modeling complementary multimodal information.

Tables~\ref{tab:models} and~\ref{tab:adabase_models} present the comparison results of AMPF-Net with various methods on the CLARE and ADABase datasets, respectively, under 10-fold cross-validation. For CLARE, the compared methods are categorized into two groups according to their input types, consistent with the experimental setup on the CL-Drive dataset. The first group takes hand-crafted features as input, including Light Gradient Boosting Machine (LGBM), LDA, RF, SVM, and XGB. The second group takes raw data as input and performs end-to-end learning, including MSVTNet, CTNet, SSTDPN, UniPhyNet \cite{qiu2025uniphynet}, and CogRepLKNet \cite{shao2026exploring}. For ADABase, we focus on comparisons with end-to-end methods that take raw signals as input. The experimental results demonstrate that AMPF-Net achieves the highest $\mathrm{Acc}_{avg}$ across all evaluated single-, dual-, triple-, and four-modality settings on both datasets, and the highest $\mathrm{F1}_{avg}$ in most settings on CLARE and all settings on ADABase. These results further support the effectiveness of AMPF-Net for cognitive workload recognition across datasets and input modality combinations.

In physiological signal research, signal characteristics often vary considerably across subjects. In practical applications, models typically encounter subjects unseen during training, making cross-subject generalization particularly important. To this end, we perform LOSO cross-validation with four input modalities on the CL-Drive, CLARE, and ADABase datasets to evaluate the cognitive workload recognition performance of AMPF-Net on unseen subjects. As shown in Table~\ref{tab:loso-four-modality}, AMPF-Net achieves the highest $\mathrm{Acc}_{avg}$ and $\mathrm{F1}_{avg}$ on all three datasets among the representative end-to-end methods compared. Specifically, across comparisons with each baseline on the three datasets, AMPF-Net achieves gains of 0.75\%-9.81\% in $\mathrm{Acc}_{avg}$ and 0.26\%-10.88\% in $\mathrm{F1}_{avg}$, and still maintains relatively high recognition performance on ADABase, with $\mathrm{Acc}_{avg}$ and $\mathrm{F1}_{avg}$ reaching 76.79\% and 75.17\%, respectively. These results indicate that AMPF-Net exhibits good cross-subject generalization, which can help the model more accurately recognize cognitive workload in unseen subjects in real-world scenarios.

\begin{table*}[width=\textwidth,cols=7,pos=t]
    \caption{Component ablation of AMPF-Net under 10-fold and LOSO cross-validation. $\mathbf{w}^{\mathrm{m}}$ and $\mathbf{w}^{\mathrm{s}}$ denote the modality-level and sample-level weights, respectively.}
    \label{tab:component_ablation}
    \centering
    \small
    \setlength{\tabcolsep}{3pt}
    \newcommand{\ablationresult}[2]{%
        \begin{tabular}[c]{@{}c@{}}#1\\(#2)\end{tabular}}
    \begin{tabular*}{\tblwidth}{@{\extracolsep{\fill}}lcccccc@{}}
        \toprule
        \multirow{2}{*}{Setting}
        & \multicolumn{3}{c}{10-fold}
        & \multicolumn{3}{c}{LOSO} \\
        \cmidrule(lr){2-4}\cmidrule(lr){5-7}
        & CL-Drive & CLARE & ADABase & CL-Drive & CLARE & ADABase \\
        \midrule
        w/o LMSM
        & \ablationresult{85.52$\pm$1.33}{84.96$\pm$1.19}
        & \ablationresult{78.89$\pm$2.57}{75.67$\pm$2.57}
        & \ablationresult{82.62$\pm$8.20}{82.47$\pm$8.37}
        & \ablationresult{59.13$\pm$18.08}{50.80$\pm$15.63}
        & \ablationresult{61.10$\pm$13.39}{46.74$\pm$8.74}
        & \ablationresult{76.34$\pm$13.61}{74.73$\pm$15.54} \\
        w/o $\mathbf{w}^\mathrm{s}$
        & \ablationresult{85.60$\pm$1.39}{84.98$\pm$1.44}
        & \ablationresult{78.78$\pm$2.17}{76.01$\pm$2.33}
        & \ablationresult{81.25$\pm$8.60}{80.60$\pm$9.81}
        & \ablationresult{59.16$\pm$19.00}{52.22$\pm$17.14}
        & \ablationresult{61.27$\pm$17.46}{47.62$\pm$11.77}
        & \ablationresult{76.17$\pm$16.03}{74.43$\pm$18.99} \\
        w/o $\mathbf{w}^\mathrm{m}$
        & \ablationresult{86.13$\pm$1.82}{85.48$\pm$2.03}
        & \ablationresult{78.74$\pm$2.30}{75.71$\pm$2.35}
        & \ablationresult{82.66$\pm$7.12}{82.30$\pm$7.65}
        & \ablationresult{63.08$\pm$18.04}{53.79$\pm$13.51}
        & \ablationresult{62.87$\pm$15.24}{48.40$\pm$15.71}
        & \ablationresult{76.28$\pm$13.26}{75.07$\pm$14.45} \\
        w/o DGASW
        & \ablationresult{85.41$\pm$1.02}{84.77$\pm$1.06}
        & \ablationresult{78.41$\pm$2.86}{75.25$\pm$2.22}
        & \ablationresult{81.55$\pm$8.68}{81.11$\pm$9.43}
        & \ablationresult{59.08$\pm$19.34}{52.27$\pm$17.48}
        & \ablationresult{61.28$\pm$21.47}{47.46$\pm$18.33}
        & \ablationresult{75.86$\pm$15.95}{74.70$\pm$17.76} \\
        w/o GTM
        & \ablationresult{85.33$\pm$1.24}{84.80$\pm$1.29}
        & \ablationresult{\textbf{79.85}$\pm$2.76}{\textbf{76.63}$\pm$1.91}
        & \ablationresult{80.86$\pm$7.01}{80.27$\pm$8.30}
        & \ablationresult{59.19$\pm$19.33}{52.86$\pm$18.35}
        & \ablationresult{61.07$\pm$18.24}{47.52$\pm$16.09}
        & \ablationresult{75.78$\pm$15.50}{74.23$\pm$17.61} \\
        Ours
        & \ablationresult{\textbf{86.36}$\pm$1.69}{\textbf{85.77}$\pm$1.82}
        & \ablationresult{79.33$\pm$2.07}{76.19$\pm$2.14}
        & \ablationresult{\textbf{83.37}$\pm$5.93}{\textbf{83.14}$\pm$6.22}
        & \ablationresult{\textbf{63.29}$\pm$17.71}{\textbf{54.04}$\pm$13.36}
        & \ablationresult{\textbf{63.50}$\pm$16.94}{\textbf{48.53}$\pm$15.26}
        & \ablationresult{\textbf{76.79}$\pm$12.56}{\textbf{75.17}$\pm$15.40} \\
        \bottomrule
    \end{tabular*}
\end{table*}

\subsection{Ablation experiment}
\label{Ablation Experiment}

We conduct systematic ablation studies on the CL-Drive, CLARE, and ADABase datasets. Each ablation setting is evaluated using both 10-fold and LOSO cross-validation to comprehensively assess the contributions of GL-STFB, RCFM, and their key components.

\subsubsection{GL-STFB}
\label{GL-STFB1}
For GL-STFB, we design two sets of ablation experiments to assess the individual contributions of its key components, LMSM and CSIM. In the first set, we retain CSIM and replace the temporal convolution kernels of different lengths across the LMSM branches with kernels of the same length to evaluate the performance gains from using different temporal receptive fields. As shown in Table~\ref{tab:component_ablation}, the single-scale variant yields lower $\mathrm{Acc}_{avg}$ and $\mathrm{F1}_{avg}$ than the model with the full LMSM on all three datasets under both cross-validation protocols. The largest decreases occur on CL-Drive under LOSO cross-validation, with decreases of 4.16\% in $\mathrm{Acc}_{avg}$ and 3.24\% in $\mathrm{F1}_{avg}$. These results indicate that using different temporal receptive fields helps extract more discriminative features from physiological signals for cognitive workload recognition.

In the second set of experiments, we retain LMSM and ablate DGASW, the core module of CSIM. Specifically, we construct three models for comparison, one with the entire DGASW module removed, one with only the modality-level weights $\mathbf{w}^\mathrm{m}$ removed, and one with only the sample-level weights $\mathbf{w}^\mathrm{s}$ removed. As shown in Table~\ref{tab:component_ablation}, removing the entire DGASW module reduces both $\mathrm{Acc}_{avg}$ and $\mathrm{F1}_{avg}$ on all three datasets under 10-fold cross-validation compared with the full model. The decreases in $\mathrm{Acc}_{avg}$ on CL-Drive, CLARE, and ADABase are 0.95\%, 0.92\%, and 1.82\%, respectively. Removing either type of weight alone also leads to varying degrees of performance degradation, indicating that both types of weights contribute to recognition performance and that using them jointly yields better results.

\begin{figure}
	\centering
	\includegraphics[width=\columnwidth]{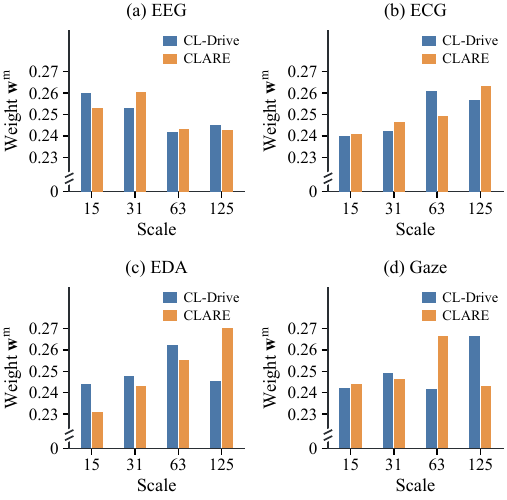}
	\caption{Learned modality-level weights $\mathbf{w}^{\mathrm{m}}$ across four temporal scales for (a) EEG, (b) ECG, (c) EDA, and (d) gaze on CL-Drive and CLARE.}
	\label{vis2}
\end{figure}

Under 10-fold cross-validation, when the sample-level weights are retained, removing only the modality-level weights reduces $\mathrm{Acc}_{avg}$ by 0.23\%-0.71\% and $\mathrm{F1}_{avg}$ by 0.29\%-0.84\% across the three datasets. These results indicate that using modality-level weights alongside sample-level weights preserves each modality's scale preferences and helps the model make more effective use of physiological signal features at different scales under multimodal inputs. To further examine modality-specific scale preferences, we visualize the modality-level weights learned on CL-Drive and CLARE (see Fig.~\ref{vis2}). The results show that EEG receives relatively high weight at shorter temporal scales, whereas relatively high weights for ECG, EDA, and gaze are primarily assigned to longer temporal scales. This pattern is consistent with our design expectations. Shorter temporal scales help capture rapid fluctuations in EEG, while longer temporal scales can provide a broader temporal context for characterizing cardiac rhythms, gradual changes in skin conductance, and sustained gaze patterns.

\begin{table*}[width=\textwidth,cols=7,pos=t]
    \caption{Comparison of fusion strategies under sample-level 10-fold and LOSO cross-validation.}
    \label{tab:rcfm}
    \centering
    \small
    \setlength{\tabcolsep}{3pt}
    \newcommand{\ablationresult}[2]{%
        \begin{tabular}[c]{@{}c@{}}#1\\(#2)\end{tabular}}
    \begin{tabular*}{\tblwidth}{@{\extracolsep{\fill}}lcccccc@{}}
        \toprule
        \multirow[c]{2}{*}{Fusion strategy}
        & \multicolumn{3}{c}{10-fold}
        & \multicolumn{3}{c}{LOSO} \\
        \cmidrule(lr){2-4}\cmidrule(lr){5-7}
        & CL-Drive & CLARE & ADABase & CL-Drive & CLARE & ADABase \\
        \midrule
        Concat
        & \ablationresult{85.18$\pm$2.04}{84.62$\pm$2.03}
        & \ablationresult{78.74$\pm$2.24}{75.48$\pm$2.24}
        & \ablationresult{81.37$\pm$9.93}{81.11$\pm$10.48}
        & \ablationresult{59.38$\pm$19.14}{52.40$\pm$16.93}
        & \ablationresult{58.54$\pm$18.69}{44.72$\pm$16.85}
        & \ablationresult{73.89$\pm$14.84}{72.11$\pm$17.19} \\
        Self-attention
        & \ablationresult{83.73$\pm$1.31}{82.96$\pm$1.49}
        & \ablationresult{78.04$\pm$1.99}{74.19$\pm$2.30}
        & \ablationresult{82.94$\pm$7.01}{82.90$\pm$7.00}
        & \ablationresult{61.05$\pm$15.18}{53.68$\pm$13.44}
        & \ablationresult{58.54$\pm$9.47}{44.64$\pm$7.03}
        & \ablationresult{74.05$\pm$15.44}{71.61$\pm$18.72} \\
        Cross-attention
        & \ablationresult{84.61$\pm$1.21}{83.98$\pm$1.23}
        & \ablationresult{78.52$\pm$2.60}{75.18$\pm$2.68}
        & \ablationresult{81.15$\pm$8.60}{80.29$\pm$10.55}
        & \ablationresult{60.70$\pm$16.37}{52.42$\pm$14.51}
        & \ablationresult{58.86$\pm$15.24}{43.87$\pm$9.72}
        & \ablationresult{75.82$\pm$14.75}{74.74$\pm$17.94} \\
        \begin{tabular}[c]{@{}l@{}} Pairwise\\cross-attention\end{tabular}
        & \ablationresult{85.26$\pm$1.22}{84.68$\pm$1.32}
        & \ablationresult{78.37$\pm$2.20}{75.65$\pm$2.06}
        & \ablationresult{81.81$\pm$9.74}{81.07$\pm$11.36}
        & \ablationresult{60.09$\pm$18.74}{52.66$\pm$15.96}
        & \ablationresult{59.11$\pm$13.46}{44.81$\pm$7.82}
        & \ablationresult{73.29$\pm$15.81}{71.19$\pm$18.70} \\
        RCFM (Ours)
        & \ablationresult{\textbf{86.36}$\pm$1.69}{\textbf{85.77}$\pm$1.82}
        & \ablationresult{\textbf{79.33}$\pm$2.07}{\textbf{76.19}$\pm$2.14}
        & \ablationresult{\textbf{83.37}$\pm$5.93}{\textbf{83.14}$\pm$6.22}
        & \ablationresult{\textbf{63.29}$\pm$17.71}{\textbf{54.04}$\pm$13.36}
        & \ablationresult{\textbf{63.50}$\pm$16.94}{\textbf{48.53}$\pm$15.26}
        & \ablationresult{\textbf{76.79}$\pm$12.56}{\textbf{75.17}$\pm$15.40} \\
        \bottomrule
    \end{tabular*}
\end{table*}

\subsubsection{RCFM}
\label{RCFM}
To evaluate the effectiveness of RCFM, we design two sets of comparative experiments. First, we remove RCFM from AMPF-Net and replace it with simple feature concatenation. As shown in Table~\ref{tab:rcfm}, the concatenation-based model yields lower $\mathrm{Acc}_{avg}$ and $\mathrm{F1}_{avg}$ than the full model with RCFM on all three datasets under both cross-validation protocols. The reductions are larger under LOSO cross-validation, with $\mathrm{Acc}_{avg}$ decreasing by 3.91\%, 4.96\%, and 2.90\% on CL-Drive, CLARE, and ADABase, respectively.

Second, we compare three commonly used attention-based fusion strategies, namely self-attention, cross-attention, and pairwise cross-attention. Specifically, the self-attention strategy first concatenates features from all modalities and then applies a single self-attention operation to the concatenated features. The cross-attention strategy uses the features of one modality as queries, concatenates the features of the remaining modalities to construct the keys and values, and then performs a single cross-attention operation. Our pairwise cross-attention strategy draws on the design described in~\cite{wang2026driver}. Each modality serves as the query modality in turn and performs pairwise cross-attention separately with each of the remaining modalities. The resulting outputs are summed to obtain the fused representation for that query modality. Finally, the fused representations of all modalities are concatenated to obtain the final fused features. As shown in Table~\ref{tab:rcfm}, RCFM achieves the highest $\mathrm{Acc}_{avg}$ and $\mathrm{F1}_{avg}$ on all three datasets under both cross-validation protocols. Compared with the three attention-based fusion strategies, RCFM improves $\mathrm{Acc}_{avg}$ across the three datasets by 0.43\%-2.63\% under 10-fold cross-validation and by 0.97\%-4.96\% under LOSO cross-validation. Both sets of experiments show that RCFM can fuse multimodal temporal features more effectively, thereby improving cognitive workload recognition performance.

\begin{figure}
	\centering
	\includegraphics[width=\columnwidth]{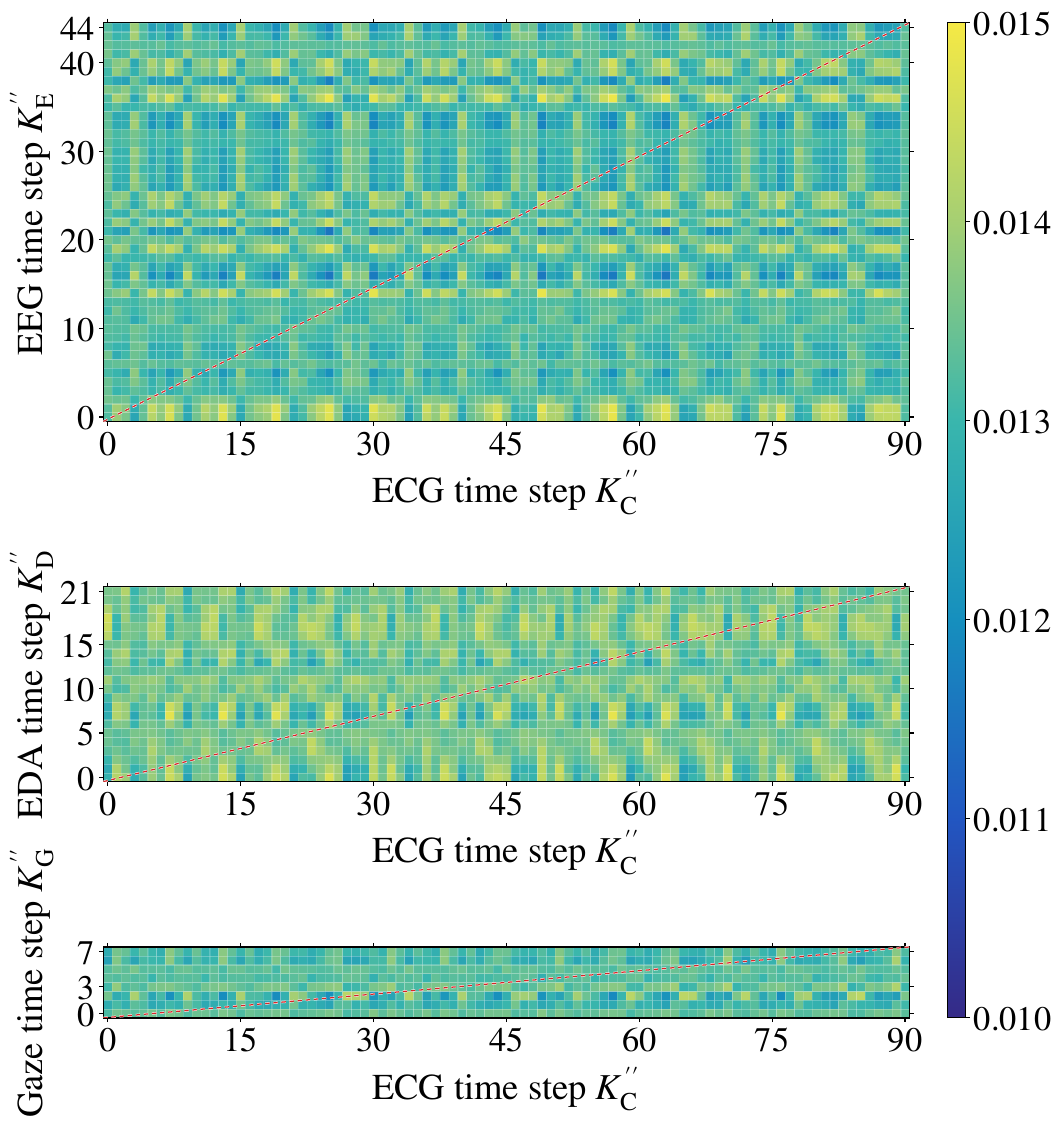}
	\caption{RCFM cross-attention weights between ECG query time steps (horizontal axis) and the feature time steps of EEG, EDA, and gaze (vertical axes, from top to bottom).}
	\label{vis3}
\end{figure}

\begin{figure*}
	\centering
	\includegraphics[width=\textwidth]{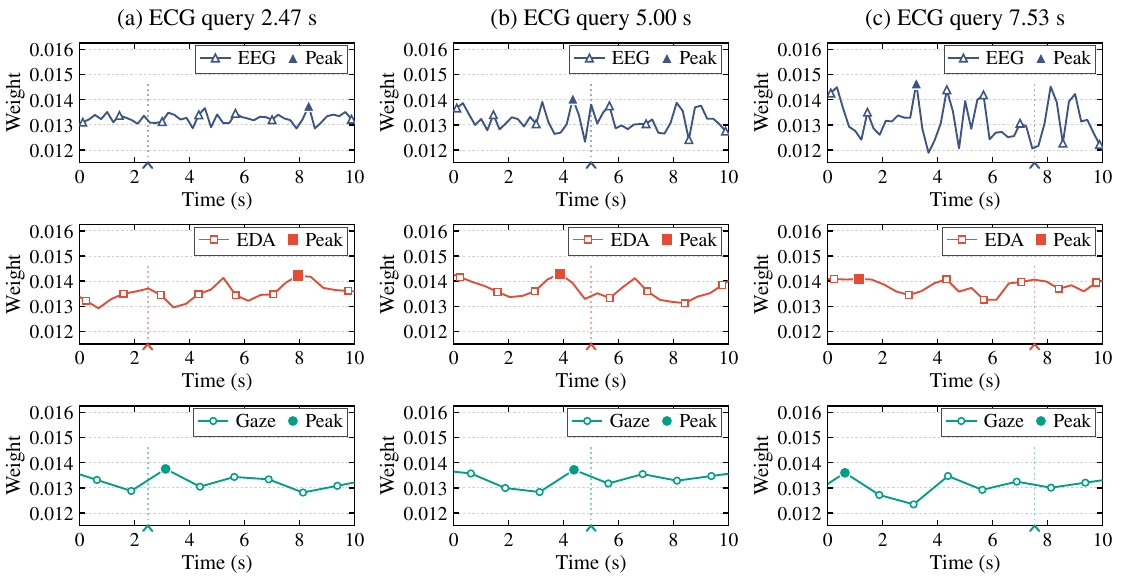}
	\caption{RCFM cross-attention weights over time for EEG, EDA, and gaze features, using ECG queries at (a) 2.47~s, (b) 5.00~s, and (c) 7.53~s.}
	\label{vis1}
\end{figure*}

To further examine whether RCFM attends to cross-modal features at different time positions, we visualize its cross-attention weights. Fig.~\ref{vis3} shows the attention weights obtained when ECG features serve as queries and EEG, EDA, and gaze features are used to construct the keys and values. The weights are generally low in the diagonal regions corresponding to matching time steps, with higher weights occurring mainly at off-diagonal positions. We further select three query time steps and visualize their corresponding attention weights (Fig.~\ref{vis1}). For example, when the ECG feature at $2.47\,\mathrm{s}$ serves as the query, the EEG feature with the highest attention weight occurs at approximately $8\,\mathrm{s}$. When the ECG feature at $5\,\mathrm{s}$ serves as the query, the EDA feature with the highest attention weight occurs at approximately $4\,\mathrm{s}$. These results show that RCFM can assign high weights to cross-modal features at different time positions. This observation is consistent with the expectation that cognitive workload cues may emerge at different times across modalities and provides qualitative support for the design of RCFM to fuse features across time positions.

We also conducted an ablation study of GTM within RCFM to assess the contribution of long-range temporal dependency modeling to cognitive workload recognition. As shown in Table~\ref{tab:component_ablation}, removing GTM reduced both $\mathrm{Acc}_{avg}$ and $\mathrm{F1}_{avg}$ in five of the six evaluation settings relative to the full model. Under 10-fold cross-validation, $\mathrm{Acc}_{avg}$ decreased by 2.51\% on ADABase. Under LOSO cross-validation, $\mathrm{Acc}_{avg}$ decreased by 4.10\% and 2.43\% on CL-Drive and CLARE, respectively. These results indicate that, by modeling dependencies between distant time steps, GTM helps integrate features across the sequence and improve cognitive workload recognition performance.

\subsection{Computational efficiency analysis}
\label{Computational efficiency analysis}

Computational efficiency is an important factor in assessing the feasibility of deploying models in ADAS. To this end, we measure the parameter count, computational cost, inference latency, and peak GPU memory usage of AMPF-Net. We also remove GL-STFB and RCFM individually to assess the additional overhead introduced by these two key designs in improving recognition performance. As shown in Table~\ref{tab:model_complexity}, the full model has only 0.60~M parameters and requires 0.2214~GFLOPs, reflecting its relatively lightweight design. In the current test environment, the model achieves an inference latency of 13.36~ms and a peak GPU memory usage of only 12.08~MiB, demonstrating good real-time inference performance and low GPU memory requirements for deployment. Although GL-STFB and RCFM introduce additional parameters and computation while improving recognition performance, this additional overhead can be considered largely negligible in light of the computational efficiency of the full model and the performance gains observed in the preceding ablation experiments. These results show that AMPF-Net improves cognitive workload recognition performance while maintaining low inference latency and GPU memory usage, demonstrating its potential for deployment in real-time ADAS applications.

\begin{table}[width=\columnwidth,cols=5,pos=t]
    \caption{Computational complexity and inference efficiency of
    AMPF-Net. Params and FLOPs denote the model parameter count and the floating-point operation count, respectively. Lat denotes inference latency and Mem denotes peak GPU memory usage.}
    \label{tab:model_complexity}
    \centering
    \small
    \setlength{\tabcolsep}{3pt}
    \begin{tabular*}{\tblwidth}{@{\extracolsep{\fill}}lcccc@{}}
        \toprule
        Model & \shortstack{Params(M)} & \shortstack{FLOPs(G)}
              & \shortstack{Lat(ms)} & \shortstack{Mem(MiB)} \\
        \midrule
        w/o RCFM    & 0.07 & 0.1471 & 6.03  & 9.85  \\
        w/o GL-STFB & 0.57 & 0.0744 & 7.55  & 11.84 \\
        Ours        & 0.60 & 0.2214 & 13.36 & 12.08 \\
        \bottomrule
    \end{tabular*}
\end{table}

\begin{table*}[width=\textwidth,cols=7,pos=t]
    \caption{Robustness of AMPF-Net to input perturbations under 10-fold cross-validation.}
    \label{tab:robustness_10fold}
    \centering
    \small
    \setlength{\tabcolsep}{3pt}
    \begin{tabular*}{\tblwidth}{@{\extracolsep{\fill}}lcccccc@{}}
        \toprule
        \multirow{2}{*}{Input condition}
        & \multicolumn{2}{c}{CL-Drive}
        & \multicolumn{2}{c}{CLARE}
        & \multicolumn{2}{c}{ADABase} \\
        \cmidrule(lr){2-3}\cmidrule(lr){4-5}\cmidrule(lr){6-7}
        & $\mathrm{Acc}_{avg}$ & $\mathrm{F1}_{avg}$ & $\mathrm{Acc}_{avg}$ & $\mathrm{F1}_{avg}$ & $\mathrm{Acc}_{avg}$ & $\mathrm{F1}_{avg}$ \\
        \midrule
        Random removal of 1 modality
        & 64.58$\pm$4.59 & 64.08$\pm$4.62
        & 62.47$\pm$1.60 & 59.72$\pm$1.46
        & 68.32$\pm$4.98 & 67.54$\pm$5.78 \\
        Random removal of 2 modalities
        & 54.58$\pm$5.32 & 52.72$\pm$6.36
        & 50.38$\pm$3.28 & 49.70$\pm$2.91
        & 60.70$\pm$4.08 & 58.70$\pm$5.06 \\
        Random removal of 1 channel
        & 80.75$\pm$1.86 & 79.88$\pm$1.85
        & 73.95$\pm$1.60 & 70.06$\pm$1.71
        & - & - \\
        Random removal of 2 channels
        & 75.78$\pm$1.90 & 74.64$\pm$1.73
        & 70.49$\pm$1.77 & 65.74$\pm$1.79
        & - & - \\
        Sensor noise
        & 75.45$\pm$5.40 & 72.20$\pm$6.67
        & 74.79$\pm$2.40 & 64.57$\pm$5.02
        & 82.86$\pm$5.84 & 82.59$\pm$6.18 \\
        Missing segment
        & 77.78$\pm$3.63 & 77.20$\pm$3.47
        & 66.59$\pm$3.20 & 64.33$\pm$3.22
        & 76.44$\pm$7.57 & 75.88$\pm$8.24 \\
        Full input (Ours)
        & \textbf{86.36}$\pm$1.69 & \textbf{85.77}$\pm$1.82
        & \textbf{79.33}$\pm$2.07 & \textbf{76.19}$\pm$2.14
        & \textbf{83.37}$\pm$5.93 & \textbf{83.14}$\pm$6.22 \\
        \bottomrule
    \end{tabular*}
\end{table*}

\subsection{Robustness analysis}
\label{Robustness Analysis}

In real-world driving, physiological signal acquisition is susceptible to interference. Road bumps and driver movements can introduce motion artifacts. Poor sensor contact or interruptions in data transmission can also lead to the loss of signal segments or even render an entire modality unavailable. Under these conditions, model robustness is essential for reliable driver cognitive workload recognition. Therefore, we use 10-fold cross-validation on the CL-Drive, CLARE, and ADABase datasets to evaluate how the performance of AMPF-Net changes under different input perturbations.

Specifically, we first train AMPF-Net on the training set, then keep its parameters fixed and apply perturbations only to the test set. We consider six perturbation conditions involving one randomly missing modality, two randomly missing modalities, one randomly missing channel, two randomly missing channels, sensor noise, and segment loss. For modality and channel loss, we set all signal values in the randomly selected modalities or channels to zero. Because each modality in ADABase contains only one channel after preprocessing, channel loss is equivalent to modality loss. We therefore omit separate channel-loss conditions for this dataset. For sensor noise, we add independent zero-mean Gaussian noise to each channel of every modality. For segment loss, we select one modality uniformly at random and set the last 50\% of the time points in all its channels to zero, retaining the first 50\% of the signals.

As shown in Table~\ref{tab:robustness_10fold}, AMPF-Net exhibits relatively small performance declines under random channel loss, sensor noise, and segment loss, maintaining relatively high $\mathrm{Acc}_{avg}$ and $\mathrm{F1}_{avg}$ scores. For example, on CL-Drive, $\mathrm{Acc}_{avg}$ remains above 75\% under all of these conditions. Performance declines more markedly when modalities are missing, particularly when two modalities are randomly missing. We believe that this may be because different modalities provide complementary cues for cognitive workload recognition. When an entire modality is missing, the lost cues are difficult to recover from the remaining modalities alone. This reduces the cross-modal information available to RCFM for fusion, thereby affecting the recognition performance of AMPF-Net. Therefore, maintaining stable cognitive workload recognition performance in the presence of missing modalities and other input perturbations is an important direction for future research.

\section{Conclusions}

This paper presents AMPF-Net, an end-to-end driver cognitive workload recognition network based on multimodal physiological signal fusion. The proposed network contains two key innovations: the global-local spatio-temporal feature extraction backbone (GL-STFB) for multi-scale spatio-temporal feature extraction and interaction, and the round-robin cross-attention fusion module (RCFM) for cross-modal physiological signal fusion. The two components collaboratively enhance the modeling capability of cognitive workload-related information, enabling AMPF-Net to achieve leading performance across multiple modality combinations under 10-fold cross-validation and with four input modalities under leave-one-subject-out cross-validation on the public CL-Drive, CLARE, and ADABase datasets. We believe that AMPF-Net and its core components can serve as a baseline for future driver cognitive workload research and have potential applications in intelligent driving systems.

\section*{CRediT authorship contribution statement}

\textbf{Wenzhuo Liu}: Investigation, Methodology, Writing - original draft, Writing - review and editing. \textbf{Yifan Duan}: Methodology, Writing - original draft. \textbf{Qiannan Guo}: Visualization, Writing - original draft. \textbf{Yunsheng Du}: Data curation. \textbf{Zhaokun Chen}: Investigation. \textbf{Zikun Zhou}: Investigation. \textbf{Zirui Li}: Investigation. \textbf{Chen Lv}: Supervision. \textbf{Wenshuo Wang}: Supervision, Writing - review and editing. \textbf{Huaping Liu}: Supervision, Writing - review and editing.

\section*{Data availability}

The data used in this study are publicly available.

\section*{Declaration of competing interest}

The authors declare that they have no known competing financial interests or personal relationships that could have appeared to influence the work reported in this paper.

\section*{Acknowledgements}

This work was supported by the National Natural Science Foundation of China (Grant No. 52572469) and the Beijing Natural Science Foundation (Grant No. L2609090). The authors would like to thank all members of the research group for their valuable discussions and support during this work.

\appendix

\section{Effect of query order in R2F}
\label{Effect of Query Order in R2F}

To examine the effect of query order on recognition performance, we use 10-fold cross-validation on the CL-Drive and CLARE datasets to compare the order we adopt and two randomly selected orders. As shown in Table~\ref{tab:query_order}, changing the query order results in only minor fluctuations, with overall recognition performance remaining stable. These results indicate that R2F is insensitive to the tested modality query orders.

\begin{table}[width=\columnwidth,cols=3,pos=t]
    \caption{Effect of query order in R2F under 10-fold cross-validation.}
    \label{tab:query_order}
    \centering
    \small
    \setlength{\tabcolsep}{3pt}
    \newcommand{\queryorderresult}[2]{%
        \begin{tabular}[c]{@{}c@{}}#1\\(#2)\end{tabular}}
    \begin{tabular*}{\tblwidth}{@{\extracolsep{\fill}}lcc@{}}
        \toprule
        Query order & CL-Drive & CLARE \\
        \midrule
        ECG $\to$ Gaze $\to$ EEG $\to$ EDA
        & \queryorderresult{86.21$\pm$1.76}{85.58$\pm$1.93}
        & \queryorderresult{78.59$\pm$2.44}{75.50$\pm$2.42} \\
        EEG $\to$ EDA $\to$ ECG $\to$ Gaze
        & \queryorderresult{86.09$\pm$1.73}{85.53$\pm$1.74}
        & \queryorderresult{78.89$\pm$2.47}{75.67$\pm$2.50} \\
        EEG $\to$ ECG $\to$ EDA $\to$ Gaze
        & \queryorderresult{86.36$\pm$1.69}{85.77$\pm$1.82}
        & \queryorderresult{79.33$\pm$2.07}{76.19$\pm$2.14} \\
        \bottomrule
    \end{tabular*}
\end{table}

\section{Computational efficiency of fusion strategies}

To further examine the impact of different fusion strategies on computational efficiency, we compared the parameter count, floating-point operations (FLOPs), inference latency, and peak GPU memory usage of AMPF-Net with self-attention, cross-attention, pairwise cross-attention, and RCFM. As shown in Table~\ref{tab:model_complexity_fusion}, both the parameter count and FLOPs with RCFM are lower than those with self-attention and slightly higher than those with cross-attention. Compared with pairwise cross-attention, RCFM has the same parameter count and peak GPU memory usage, comparable FLOPs, and an inference latency that is 4.90~ms lower. These results indicate that RCFM achieves higher $\mathrm{Acc}_{avg}$ and $\mathrm{F1}_{avg}$ (Table~\ref{tab:rcfm}) with almost no additional computational overhead.

\begin{table}[width=\columnwidth,cols=5,pos=t]
    \caption{Computational efficiency of AMPF-Net with different fusion strategies.}
    \label{tab:model_complexity_fusion}
    \centering
    \small
    \setlength{\tabcolsep}{3pt}
    \begin{tabular*}{\tblwidth}{@{\extracolsep{\fill}}lcccc@{}}
        \toprule
        Fusion strategy & \shortstack{Params(M)} & \shortstack{FLOPs(G)}
              & \shortstack{Lat(ms)} & \shortstack{Mem(MiB)} \\
        \midrule
        Self-attention & 1.14 & 0.3018 & 11.82  & 14.52 \\
        Cross-attention     & 0.51 & 0.1886 & 11.62 & 11.75 \\
        \begin{tabular}[c]{@{}l@{}}Pairwise\\cross-attention\end{tabular} & 0.60 & 0.2189 & 18.26 & 12.08 \\
        RCFM (Ours) & 0.60 & 0.2214 & 13.36 & 12.08 \\
        \bottomrule
    \end{tabular*}
\end{table}

\section{Effect of the number of R2F layers}

We use 10-fold cross-validation on CL-Drive, CLARE, and ADABase to analyze the effect of the number of R2F layers on model performance. As shown in Table~\ref{tab:number_of_R2F_layers}, we compare four configurations with 1, 2, 4, and 8 layers. The two-layer configuration achieves the highest $\mathrm{Acc}_{avg}$ and $\mathrm{F1}_{avg}$ among the tested configurations on all three datasets. We believe that the performance gain from increasing the depth from one to two layers may arise because the second layer builds on the features produced by the first round of fusion to further integrate complementary information across modalities. As the depth increases further, the additional layers extract limited complementary information, and repeated cross-modal interactions may weaken some modality-specific discriminative cues.

\begin{table}[width=\columnwidth,cols=4,pos=t]
    \caption{Performance with different numbers of R2F layers on CL-Drive, CLARE, and ADABase.}
    \label{tab:number_of_R2F_layers}
    \centering
    \small
    \setlength{\tabcolsep}{3pt}
    \newcommand{\layerresult}[2]{%
        \begin{tabular}[c]{@{}c@{}}#1\\(#2)\end{tabular}}
    \begin{tabular*}{\tblwidth}{@{\extracolsep{\fill}}lccc@{}}
        \toprule
        R2F layers & CL-Drive & CLARE & ADABase \\
        \midrule
        $S$ = 1
        & \layerresult{84.91$\pm$1.35}
                      {84.25$\pm$1.43}
        & \layerresult{78.63$\pm$1.98}
                      {75.23$\pm$2.10}
        & \layerresult{82.30$\pm$8.46}
                      {82.06$\pm$8.79} \\
        \addlinespace[2pt]
        $S$ = 2
        & \layerresult{\textbf{86.36{\boldmath$\pm$}1.69}}
                      {\textbf{85.77{\boldmath$\pm$}1.82}}
        & \layerresult{\textbf{79.33{\boldmath$\pm$}2.07}}
                      {\textbf{76.19{\boldmath$\pm$}2.14}}
        & \layerresult{\textbf{83.37{\boldmath$\pm$}5.93}}
                      {\textbf{83.14{\boldmath$\pm$}6.22}} \\
        \addlinespace[2pt]
        $S$ = 4
        & \layerresult{85.22$\pm$1.37}
                      {84.63$\pm$1.39}
        & \layerresult{78.85$\pm$2.59}
                      {76.08$\pm$2.53}
        & \layerresult{81.68$\pm$9.16}
                      {81.23$\pm$10.11} \\
        \addlinespace[2pt]
        $S$ = 8
        & \layerresult{85.98$\pm$1.54}
                      {85.38$\pm$1.68}
        & \layerresult{78.89$\pm$2.51}
                      {75.81$\pm$2.51}
        & \layerresult{79.71$\pm$8.90}
                      {79.46$\pm$9.03} \\
        \bottomrule
    \end{tabular*}
\end{table}

\section{Statistical significance analysis}

\begin{table}[t]
    \caption{Stratified paired bootstrap comparisons of AMPF-Net with baseline models across CL-Drive, CLARE, and ADABase under dataset-specific four-modality input configurations and LOSO cross-validation. $\Delta\mathrm{Acc}$ and $\Delta\mathrm{MF1}$ denote the mean improvements in accuracy and Macro-F1, respectively, of AMPF-Net over each baseline, with equal weighting across the three datasets. CI denotes the confidence interval.}
    \label{tab:bootstrap-comparison}
    \centering
    \small
    \setlength{\tabcolsep}{2pt}
    \renewcommand{\arraystretch}{1.12}
    \begin{tabular*}{\columnwidth}{@{\extracolsep{\fill}}lcccc@{}}
        \toprule
        Model
        & $\Delta\mathrm{Acc}$
        & \textbf{95\% CI}
        & $\Delta\mathrm{MF1}$
        & \textbf{95\% CI} \\
        \midrule
        CTNet
        & +5.66 & [1.97,\,\phantom{0}9.50]
        & +5.37 & [\phantom{$-$}2.11,\,\phantom{0}8.93] \\
        MSVTNet
        & +6.39 & [1.86,\,11.06]
        & +5.86 & [\phantom{$-$}1.40,\,10.42] \\
        SSTDPN
        & +3.57 & [0.04,\,\phantom{0}7.16]
        & +2.99 & [$-$0.72,\,\phantom{0}6.91] \\
        UniPhyNet
        & +5.86 & [1.93,\,10.17]
        & +6.04 & [\phantom{$-$}2.63,\,10.10] \\
        CogRepLK
        & +5.48 & [1.34,\,10.11]
        & +3.89 & [\phantom{$-$}0.23,\,\phantom{0}8.16] \\
        \bottomrule
    \end{tabular*}
\end{table}

To further assess the performance gains of AMPF-Net over the major baseline models and the statistical reliability of these gains, we conducted paired statistical comparisons between AMPF-Net and each of the five baselines, namely CTNet, MSVTNet, SSTDPN, UniPhyNet, and CogRepLKNet, using a stratified paired bootstrap approach under the four-modality input configuration specific to each dataset. Within each dataset, all models were evaluated using the same input modalities and identical LOSO cross-validation test splits. Specifically, we treated each subject as the statistical unit and calculated the subject-level differences in Acc and Macro-F1 between AMPF-Net and each baseline. Given the differences in the number of subjects and data distributions across datasets, we stratified the resampling by dataset and generated 100,000 bootstrap resamples with replacement independently within CL-Drive, CLARE, and ADABase, preserving the subject-level pairing across models in each resample. For each bootstrap resample, we calculated the mean performance difference within each dataset and then averaged these differences across the three datasets with equal weights. The 95\% confidence intervals (CIs) were subsequently estimated from the resulting bootstrap distributions. A performance difference was considered statistically significant if the corresponding confidence interval did not include zero.

As shown in Table~\ref{tab:bootstrap-comparison}, AMPF-Net achieved mean improvements ranging from 3.57\% to 6.39\% in accuracy and from 2.99\% to 6.04\% in Macro-F1 over the five baseline models. In terms of accuracy, the improvements achieved by AMPF-Net over all five baseline models were statistically significant. In terms of Macro-F1, AMPF-Net achieved statistically significant improvements over CTNet, MSVTNet, UniPhyNet, and CogRepLKNet. Overall, AMPF-Net achieved positive performance gains in all 10 paired comparisons, nine of which reached statistical significance, further supporting the overall performance advantage of AMPF-Net across the three datasets.

\bibliographystyle{cas-model2-names}
\bibliography{cas-refs}

\end{document}